\documentclass{article} % For LaTeX2e
\usepackage{iclr2027_conference,times}

\usepackage{amsmath,amsfonts,bm}

\def\eqref#1{equation~\ref{#1}}
\def\1{\bm{1}}

\DeclareMathAlphabet{\mathsfit}{\encodingdefault}{\sfdefault}{m}{sl}
\SetMathAlphabet{\mathsfit}{bold}{\encodingdefault}{\sfdefault}{bx}{n}

\usepackage{amsmath,amsfonts,bm}

\def\eqref#1{equation~\ref{#1}}
\def\1{\bm{1}}

\DeclareMathAlphabet{\mathsfit}{\encodingdefault}{\sfdefault}{m}{sl}
\SetMathAlphabet{\mathsfit}{bold}{\encodingdefault}{\sfdefault}{bx}{n}

\newcommand{\matR}{\ensuremath{\mathbb R}}

\newcommand{\matE}{\ensuremath{\mathbb E}}

\newcommand{\matM}{\ensuremath{\mathcal M}}

\newcommand{\matN}{\ensuremath{\mathcal N}}

\newcommand{\defeq}{\vcentcolon=}

\newcommand{\matG}{\ensuremath{\mathcal G}}

\newcommand{\transmatrix}{\ensuremath{G}}
\newcommand{\actionmatrix}{\ensuremath{H}}

\newcommand{\St}{\operatorname{St}}

\newcommand{\actionrmat}{\ensuremath{R}}
\newcommand{\statermat}{\ensuremath{Q}}

\newif\ifcomments
     \commentstrue
\ifcomments

    \newcommand{\arjun}[1]{{\color{red}[\textsc{Arjun}: \emph{#1}]}}

    \newcommand{\saket}[1]{{\color{blue}[\textsc{Saket}: \emph{#1}]}}

\else
    \newcommand{\arjun}[1]{}
    
    \newcommand{\saket}[1]{}
    
\fi

\newcommand{\msign}{\operatorname{msign}}
\newcommand{\skewop}{\operatorname{skew}}
\newcommand{\Skew}{\operatorname{Skew}}
\newcommand{\rot}{\operatorname{rot}}

\usepackage{xcolor}
\usepackage{hyperref}
\hypersetup{hidelinks}
\usepackage{url}
\usepackage{mathtools}
\usepackage{amssymb}
\usepackage{booktabs}
\usepackage{wrapfig}
\usepackage{comment}
\usepackage{subcaption}
\usepackage{amsthm}
\usepackage{algorithm}
\usepackage{multirow}
\usepackage{algorithmicx}
\usepackage{algcompatible}
\usepackage{enumitem}
\usepackage{algpseudocode}

\definecolor{skewoncol}{HTML}{2E3338}
\definecolor{parsevalcol}{HTML}{D9B45B}
\definecolor{adamwcol}{HTML}{6E9BC9}

\newcommand{\legendkey}[2]{%
  \raisebox{-0.10em}{\textcolor{#1}{\rule{2.6em}{0.85em}}}\hspace{0.5em}#2%
}
\definecolor{muoncol}{HTML}{8AA87B}

\newcommand{\methodlegend}{%
  \par\vspace{0.7em}
  \centerline{%
    \legendkey{skewoncol}{Skewon}\hspace{2.0em}%
    \legendkey{parsevalcol}{Parseval}\hspace{2.0em}%
    \legendkey{adamwcol}{AdamW}\hspace{2.0em}%
    \legendkey{muoncol}{Muon}%
  }%
  \vspace{0.3em}%
}
\newtheorem{lemma}{Lemma}

\title{Preserving Plasticity in Continual Robot Learning from Pixels with Stiefel-Constrained Optimization}

\author{Saket Tiwari\thanks{Corresponding author. Email: \href{mailto:sakett786@gmail.com}{\texttt{sakett786@gmail.com}}.}\ \ \ \   Yao Qin \\
Department of Electrical and Computer Engineering \\
University of California, Santa Barbara}

\iclrfinalcopy
\begin{document}

\maketitle

\begin{abstract}
A robotic agent that continually learns new tasks from pixel-based inputs must maintain the plasticity of deep neural networks that process high-dimensional observations.
We show that existing methods based on regularizing neural network parameters to mitigate loss of plasticity remain insufficient in the continual visual-control settings.
We show that changing the optimizer from AdamW to Skewon \citep{solonko2026muon} mitigates the loss of plasticity.
The Skewon optimizer constrains the parameter matrices of the deep neural network to the Stiefel manifold, meaning their columns are orthonormal.
Prior work in continual reinforcement learning encourages this property through regularization, whereas Skewon enforces it as a hard constraint.
We demonstrate continual learning from images for up to 100 million frames for locomotion tasks using the proximal policy optimization algorithm and Skewon.
We further demonstrate its efficacy in simulated manipulation tasks.
We introduce a new optimizer: Gram-Skewon, which preserves pretrained weight Gram matrices, which is applied to continual behavior cloning for manipulation tasks using the SO-101 robotic arm in the physical world and outperforms AdamW.
Gram-Skewon achieves 62\% success versus 37\% for AdamW in the real-world task chain.
\end{abstract}

\section{Introduction}

An intelligent agent interacts with an ever-changing world and learns continually from it.
Imagine a robotic arm deployed in a warehouse that learns a stream of manipulation tasks: picking boxes, placing them on conveyor belts or in containers, and stacking them for storage.
Reinforcement learning (RL) models learning through interaction \citep{Sutton1998IntroductionTR}, and agents using deep neural networks (DNNs) have been remarkably successful \citep{ouyang2022training, kaufmann2023champion}.
A robotic deep RL agent must complete such task streams from high-dimensional observations using its actuators over long time horizons.

The big world hypothesis says that an agent's capacity is limited relative to the complexity of its environment \citep{javed2024big}.
A warehouse robot must manipulate many different objects while wear and tear change its movement dynamics.
Its success therefore depends on remaining able to learn as new tasks and conditions arise, making plasticity essential.
We study this problem in online continual learning, where the agent learns from data obtained through current interactions with the environment.

Deep RL agents lose their ability to learn, which is called loss of plasticity \citep{dohare2024loss}.
This phenomenon is observed when the data distribution, from which the agent learns, changes over time.
This has been well studied and documented for robotic control from low-dimensional proprioceptive states \citep{dohare2024loss, pmlr-v70-cisse17a}.
This is so because the matrices that parameterize the DNNs can exhibit pathological behavior that leads to saturation of neuronal activations.
However, loss of plasticity in control from high-dimensional observations, such as images used for robotic manipulation, remains under-studied.
As tasks change, shifts in observation distributions and control requirements demand continued adaptation of the DNN's representations and policy, making plasticity essential.

We demonstrate that preserving a property $W^{\top} W = I$ of a matrix $W \in \matR^{m \times n}$ mitigates the loss of plasticity.
Such matrices are called Stiefel matrices, and their set is denoted by $\St(m, n)$ with orthonormal columns.
A deep RL agent learns by taking steps in the direction of solving a task by updating its parameter matrices using an optimization algorithm.
We show that maintaining this property while taking these steps makes the DNN well-behaved for continual learning. 
It ensures that there are sufficiently many directions for the matrices to change in despite the ever-changing and never-ending nature of the continual learning problem.

We apply the recently proposed Skewon optimizer \citep{solonko2026muon}, which enforces this property as a hard constraint in the optimizer rather than as a penalty in the loss.

\begin{figure*}[t]
    \centering
    \begin{subfigure}{0.19\textwidth}
        \centering
        \includegraphics[width=\linewidth]{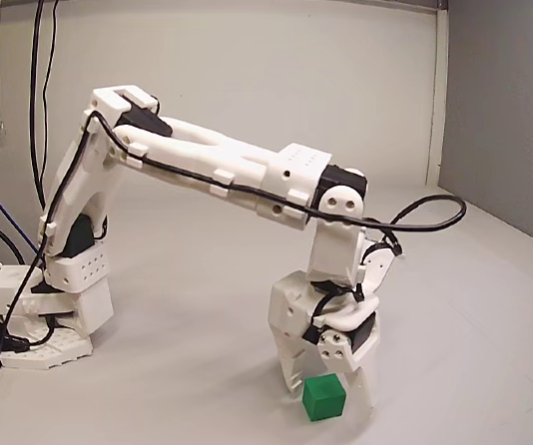}
        \caption{Task 1: Pick}
        \label{fig:img1}
    \end{subfigure}
    \hfill
    \begin{subfigure}{0.19\textwidth}
        \centering
        \includegraphics[width=\linewidth]{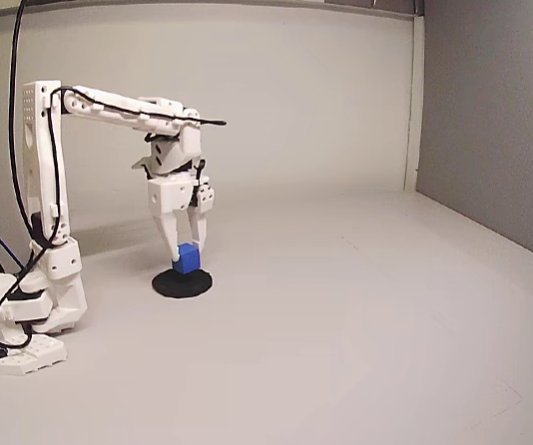}
        \caption{Task 2: Place}
        \label{fig:img2}
    \end{subfigure}
    \hfill
    \begin{subfigure}{0.19\textwidth}
        \centering
        \includegraphics[width=\linewidth]{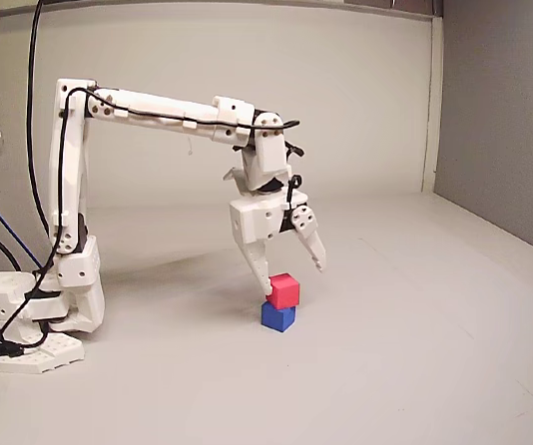}
        \caption{Task 3: Stack}
        \label{fig:img3}
    \end{subfigure}
    \hfill
    \begin{subfigure}{0.19\textwidth}
        \centering
        \includegraphics[width=\linewidth]{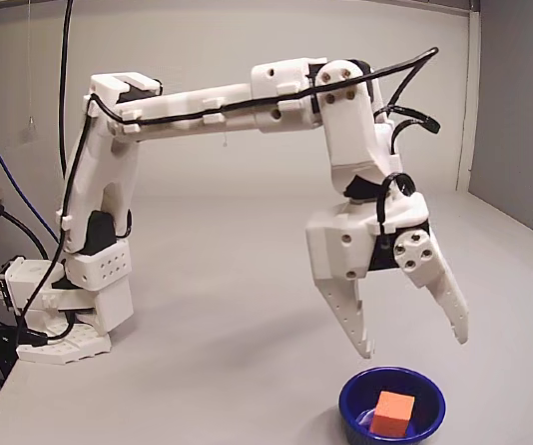}
        \caption{Task 4: Cup}
        \label{fig:img4}
    \end{subfigure}
    \hfill
    \begin{subfigure}{0.19\textwidth}
        \centering
        \includegraphics[width=\linewidth]{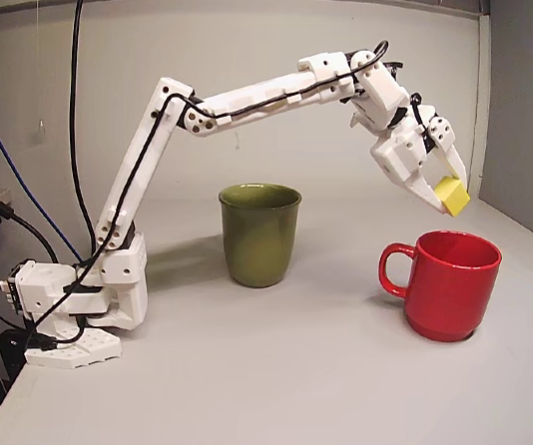}
        \caption{Task 5: Sort}
    \end{subfigure}

    \caption{We fine-tune SmolVLA sequentially on these tasks using our optimizer: \textbf{Gram-Skewon}. Our optimizer achieves a 62\% success rate as opposed to a 37\% success rate achieved by AdamW on the last task.}
    \label{fig:real_world}
    \vspace{-2em}
\end{figure*}

Our contributions are as follows.
\begin{enumerate}[leftmargin=*, nosep]
    \item \textbf{Plasticity through the optimizer.} We show that enforcing orthonormality as a hard constraint preserves plasticity in continual control from pixels where encouraging it does not. On the last of the five ManiSkill SO-100 tasks \citep{taomaniskill3}, Parseval regularization \citep{chung2024parseval} reaches $25\%$ success, and Skewon reaches $63\%$. In MuJoco domains for locomotion \citep{Todorov2012MuJoCoAP} we demonstrate that Skewon far out-performs all the other methods by remaining plastic until the last task.
    \item \textbf{Gram-Skewon.} We introduce a new optimizer for pretrained networks, whose weights do not satisfy $W^{\top} W = I$. Gram-Skewon holds $W^{\top} W$ at its pretrained value, which requires a new step-size metric and an inverse-free retraction (Section 6). Continually fine-tuning SmolVLA \citep{shukor2025smolvla}, with nearly 100 million tunable parameters, on a physical SO-101 arm, it raises final-task success from $37\%$ to $62\%$ over AdamW (Figure~\ref{fig:real_world}).
    \item \textbf{Continual control from pixels at scale.} We study loss of plasticity in continuous control from images for up to 100 million frames with PPO \citep{Schulman2017ProximalPO}, and show that AdamW loses plasticity despite layer normalization, L2 regularization, reward normalization, and Swish activations. We are the first to demonstrate this for robotic control in pixel based environments.
\end{enumerate}
We also provide a linear-quadratic-regulator testbed in which Skewon outperforms tuned AdamW, and which motivates the connection between the input-output Jacobian norm and plasticity.

\section{Related Work}

Continual learning has been an active area of research for decades \citep{ring1994continual, ring2005toward, carlson2010toward, nguyen2017variational, baker2023domain, abel2023definition}.
\citet{dohare2024loss} systematically study loss of plasticity in deep RL agents.
Dormant neurons exhibit low average absolute activation relative to other neurons in the same layer over the input distribution \citep{sokar2023dormant}.
They show that resetting the parameters associated with the neurons and bringing them back from dormancy mitigates loss of plasticity.
This is a data-based approach: the neuron activations are measured for varying data input \citep{sokar2023dormant, ceron2024in}.
A similar data-based approach uses the \emph{effective feature rank}, which is a proxy for the rank of features of a DNN \citep{kumar2020implicit}.
\citet{prakash2026spectral} propose to regularize the effective rank to maintain plasticity.
Similarly, \citet{lewandowski2025learning} regularize layer-wise Jacobians, which are data-dependent.
Estimating data-dependent statistics can introduce additional computational overhead and sampling variance.

Prior work also studies plasticity loss from pixels in discrete-action Atari
\citep{abbas2023loss, sokar2023dormant}. We instead study continuous robotic control environments.

Parallelly, there are parameter-based interventions which do not use data samples to maintain plasticity.
The simplest intervention is to regularize with the L2-norm, which prevents the parameters from approaching very high magnitudes and has the downstream effect of keeping the data-based measures such as neuron activation, effective rank and layer-wise Jacobian spectra well behaved \citep{lyle2024disentangling, prakash2026spectral}.
\citet{lyle2024disentangling} demonstrate how a combination of layer-norm, reward normalization, and L2 regularization mitigates loss of plasticity.
\citet{prakash2026spectral} also combine parameter-based L2-regularization with data-dependent effective rank regularization to demonstrate state-of-the-art performance for toy image classification tasks such as CIFAR and ImageNet.
\citet{prakash2026spectral} also show that parameter-based methods are 55.04\% faster than their method even in a toy setting.
\citet{ash2020warm} reset weights and add random noise in a method named Shrink \& Perturb, which is also data-dependent.
\citet{chaudhry2020continual} show that retracting the parameter matrices to the Stiefel manifold enables continual learning in image classification.
Similarly, \citet{chung2024parseval} regularize the network by penalizing its squared L2-distance, or distance under the Frobenius norm, to the Stiefel manifold: $||W W^\top - I||_F$ which they call Parseval regularization.
They present empirical results in the low-dimensional RL setting.
\citet{chung2024parseval} also show that the Parseval regularization method outperforms Layernorm, Shrink \& Perturb \citep{ash2020warm}, and regenerative regularization \citep{Kumar2023MaintainingPI}.
Recently \citet{rosseau2026preserving} have also shown the efficacy of Parseval-like regularization for continual RL.
They achieve this by ensuring that the input-output Jacobian remains well conditioned.

Our work also introduces and evaluates a parameter-based intervention: constraining the matrices to the Stiefel manifold.
Gram-Skewon preserves the pretrained weight geometry without requiring an initial projection onto the Stiefel manifold, allowing adaptation to begin from the original pretrained model.
We move the intervention of constraining the parameter matrices from the loss function, via a regularizing term, to the optimizer and see significantly improved returns.
Most previous work on the preservation of plasticity in RL for robotic control shows results in the setting where the agent has access to low-dimensional proprioceptive states \citep{dohare2024loss, chung2024parseval}.
To the best of our knowledge, we are the first to study loss of plasticity in continual robotic control with continuous actions from pixel observations.

We also compare loss of plasticity on other methods that utilize matrix geometry for optimization \citep{liu2025muon}. 

We first show that deep RL agents in environments with high-dimensional observations face a challenge maintaining plasticity under all the popular interventions \citep{lyle2022understandingpreventingcapacityloss, chung2024parseval, prakash2026spectral}.
We then show the efficacy of the Skewon optimizer for pixel-based control environments \citep{Todorov2012MuJoCoAP, mcinroe2025pixelbrax, taomaniskill3}.

\section{Background}

We present technical background for measuring loss of plasticity and its connection to the input-output Jacobian matrix.
Specifically, we define the input-output Jacobian and how it tracks plasticity.
Additionally, we describe the optimizer that takes gradient steps under the  constraint $W^{\top} W = I$.

\subsection{Measuring Loss of Plasticity}
\label{sec:input-output}

We measure loss of plasticity through declining returns and study the input-output Jacobian norm at each task's start.
The Jacobian discussion is intended for intuitive motivation: ours is primarily empirical work, built on the theoretically grounded work of \citet{rosseau2026preserving}, and we introduce the Jacobian to set the stage for the correlation between its norm and plasticity that we report.
Stiefel constraints fix the weight matrices' singular values at one, motivating our study of how this structure affects the Jacobian and plasticity.
The Jacobian of a scalar function $f : \matR^n \to \matR$, denoted by $\nabla f(x) |_{x = v} = \partial f(x) / \partial x |_{x = v} = \nabla_x f(x)^{\top} \in \matR^{1 \times n}$, is a vector that captures how the function changes along different dimensions in the neighborhood of the input vector $v$.
For a function with a vector output of $m$ dimensions, the Jacobian is an $m \times n$ matrix.
We define it for a simple feed-forward network, without biases.
It has parameter matrices $W_1, W_2, \ldots W_L$ and the following parameterization: $F(x, W_1, W_2, \ldots W_L) = W_L \Phi(W_{L -1} \ldots \Phi(W_1 x))$ where $\Phi$ is a non-linearity applied element-wise.
A neuron's activation at index $i$ for layer $l$ is $\phi_{i, l}(x) = \Phi(W_l \ldots \Phi ( W_1 x ))[i]$.
The feature vector at layer $l$ for data point $x$ is the concatenation of activations $\phi_{i, l}(x)$ across all $i$ and is denoted by $\phi_l(x)$.
Define $\phi_0(x) = x$. The diagonal matrix of activation derivatives
at layer $l$ is
\[
D_l(x)
=
\operatorname{diag}\!\left(
\Phi'\!\left(W_l \phi_{l-1}(x)\right)
\right),
\qquad l = 1,\ldots,L-1,
\]
where $\Phi'$ is applied element-wise to the pre-activation vector
$W_l \phi_{l-1}(x)$.
Thus, the Jacobian is defined as:
$
J(x) = \partial F(x; W_1, \ldots, W_L)/ \partial x
= W_L D_{L-1}(x) W_{L-1} \cdots D_1(x) W_1.
$

\citet{pmlr-v80-xiao18a} condition the Jacobian singular values to improve image classification accuracy using DNNs.
\citet{rosseau2026preserving} apply this to continual learning to provide further theoretical analysis, arguing that a well-conditioned input-output Jacobian mitigates loss of plasticity and supporting this with a first-order argument.
We briefly present it here.
Denoting the empirical neural tangent kernel (NTK) as $K_{\theta}(X) = J_{\theta}(X) J_{\theta}(X)^{\top}$, where $J_{\theta}(X) = \partial F(X; \theta) / \partial \theta$ is the Jacobian with respect to the parameters, the first-order change in loss under a task-gradient $g$ at task index $\tau$ is $\Delta \mathcal{L}_{\tau} = -\eta\, g^{\top} K_{\theta}(X_{\tau})\, g + O(\eta^2)$, where $\eta$ is the learning rate, $\mathcal{L}_{\tau}$ is the loss for task $\tau$, and $X_{\tau}$ is the input dataset for task $\tau$.
Ensuring that the learning rate satisfies $\eta \lesssim 1 / \lambda_{\max}(K_{\theta}(X))$, so that learning remains convergent, the worst-case decrease in loss over unit-norm task-gradient directions is $\lambda_{\min}(K_{\theta}(X)) / \lambda_{\max}(K_{\theta}(X))$, which is maximised exactly when $\lambda_{\min} = \lambda_{\max}$, i.e.\ when $K_{\theta}(X)$ is isotropic.
They summarise this as: ``task-agnostic plasticity is therefore controlled by the anisotropy (condition number) of the empirical NTK rather than its scale: anisotropy forces the learning rate to respect the largest eigenvalue while progress along the smallest-eigenvalue directions stalls.''
Their Section 2.3 connects this to the input-output Jacobian: under a task-agnostic input prior with $\mathbb{E}[X X^{\top}] = I_n$, a dynamically isometric network --- one whose input-output Jacobian singular values remain concentrated near one --- has an empirical NTK that concentrates near isotropy in expectation.
We show that this dynamical anisotropy is also related to reduction in Jacobian norm.

Intuitively, a larger norm of the input-output Jacobian matrix for a DNN means that the function output changes significantly with perturbations of its input and therefore the agent can use rewards from the environment along with these perturbations to learn.
In contrast, a DNN whose outputs do not change much across perturbations cannot obtain this reward-based feedback.
Further, restricting the parameter matrices to the Stiefel manifold fixes their singular values at unity, preventing the linear transformations from introducing ill-conditioning and potentially improving the conditioning of the input-output Jacobian, although its spectrum also depends on the activation derivatives $D_l(x)$.
We present $\|J(x)\|_F$ in our main experiments and, for the LQR chains, also measure conditioning directly through the condition number $\kappa(J) = \sigma_{\max}(J(x)) / \sigma_{\min}(J(x))$ over the non-zero singular values.
We note that this evidence is correlational: we report that chains reaching a smaller $\|J(x)\|_F$ attain lower mean task return, and take \citet{rosseau2026preserving} as the account of why the two should be related, rather than establishing that relationship ourselves.

\subsection{Gradient Updates with Retraction to Stiefel Manifold}
\label{sec:retraction_steifel}

\begin{wrapfigure}{r}{0.32\linewidth} 
\centering 
\includegraphics[width=\linewidth]{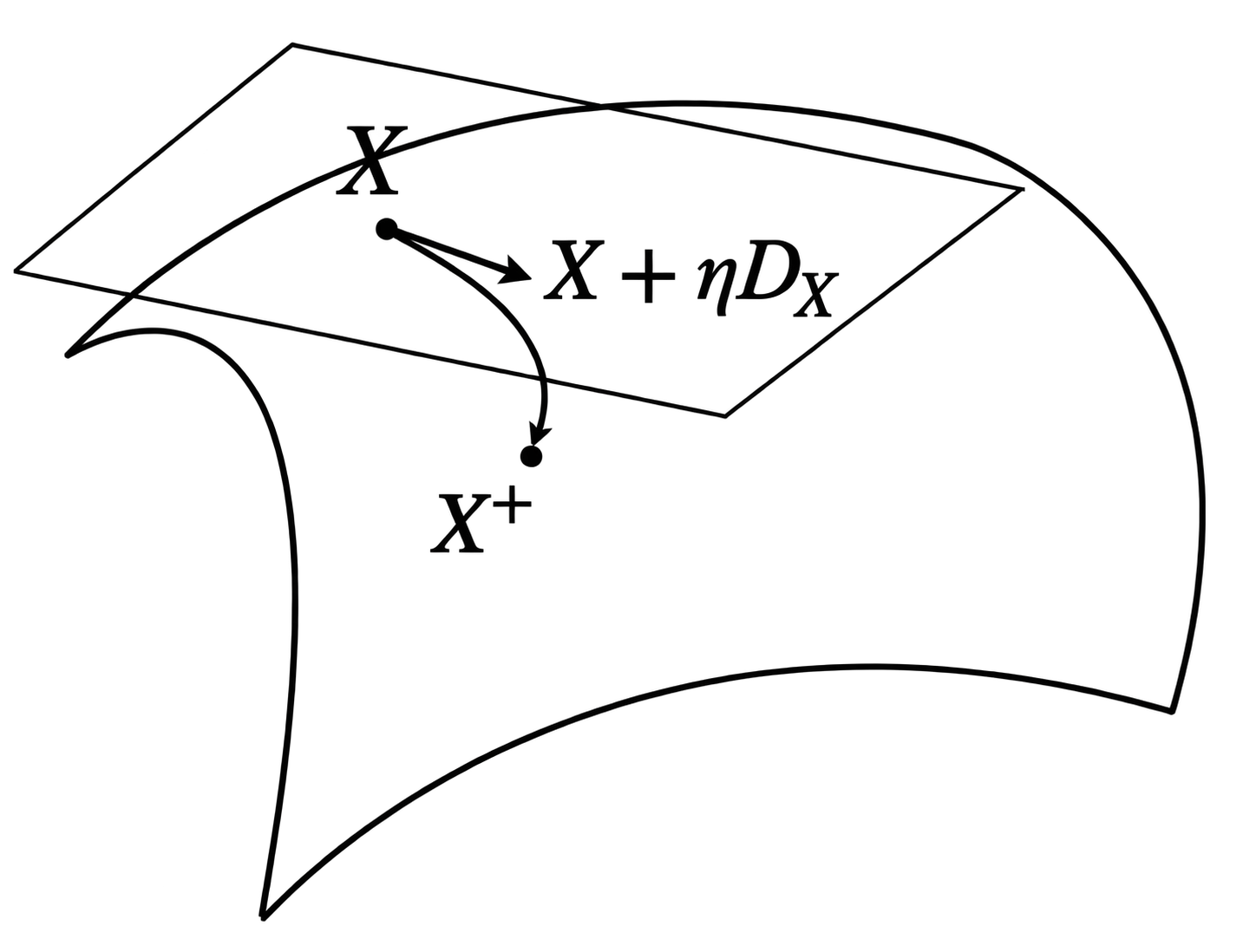} 
\caption{Vanilla gradient steps can move the matrix off the manifold; the retraction pulls it back.} 
\label{fig:stiefel_retraction} 
\vspace{-0.5em}
\end{wrapfigure}

Our parameter-based approach to mitigating loss of plasticity introduces two key perspectives: treating matrices as operators rather than vectors and imposing a strict constraint rather than regularizing the matrices.
At their core, deep neural networks are a composition of matrix multiplications interposed by non-linearities.
A deep RL agent learns by updating its parameters, the weights of the matrices, by taking gradient ascent steps in the direction of its objective.
The Muon optimizer \citep{jordan2024muon}, which treats these matrices as operators rather than a flattened vector, has shown improved empirical performance over AdamW in supervised learning settings.
Another relevant extension of this approach is to restrict the matrices to the \textit{Stiefel manifold} \citep{absil2008optimization, wen2013feasible, bernstein2025manifolds}, the set of matrices in $\matR^{d\times k}$ with orthonormal columns:
\[
\St(d,k) \defeq {X \in \matR^{d\times k}: X^\top X = I_k},
\qquad d \geq k.
\]
A standard Euclidean gradient update generally does not preserve this constraint.
Optimization on the Stiefel manifold therefore constructs an update direction in the tangent space,
\[
T_X\St(d,k)
= {Z \in \matR^{d\times k}: X^\top Z + Z^\top X = 0},
\]
and applies a retraction to map the resulting step back onto the manifold \citep{absil2008optimization}.

Let $X \in \matR^{d \times d}$ be a square parameter matrix constrained to the Stiefel manifold, and let $D_X$ denote the Euclidean gradient of the objective being maximized.
One such update uses the Cayley retraction:
\begin{equation}
\label{eq}
\Omega_X \defeq D_X X^{\top} - X D_X^{\top},
\qquad
X^+ =
\left(I_d - \frac{\eta}{2}\Omega_X\right)^{-1}
\left(I_d + \frac{\eta}{2}\Omega_X\right)X,
\end{equation}
where $\eta$ is the learning rate, $\Omega_X$ is skew-symmetric, and $\Omega_X X$ is a tangent ascent direction.
The superscript $+$ denotes the updated parameter matrix after one step.
This update preserves orthogonality, ensuring that the constrained parameter matrices remain on the Stiefel manifold throughout training, provided they are initialized on the manifold \citep{absil2008optimization, wen2013feasible}.
This line of work has recently been applied to optimization of large language models \citep{modula-docs, bernstein2025manifolds, thinkingmachines2026inkling}.

In practice, directly evaluating the Cayley update requires a matrix equation to be solved with $O(d^3)$ cost, which can be expensive for large parameter matrices of the DNNs.
For our empirical analysis, we use \textbf{Skewon} \citep{solonko2026muon}, which provides a closed-form solution for the spectral-norm-constrained tangent update underlying Stiefel Muon.
Given a gradient or momentum matrix $M_X$ oriented toward ascent, its update takes the form
\begin{align*}
N_X \defeq \frac{1}{2}
\left(M_X X^\top - X M_X^\top\right)&,
\qquad
\Xi_{\mathrm{opt}} = \operatorname{polar}_0(N_X)X,
\qquad\\
X^+ = R_X\left(\eta\Xi_{\mathrm{opt}}\right) &,
\end{align*}
where $\operatorname{polar}_0(N_X)=U V^\top$ for the compact SVD $N_X=U\Sigma V^\top$.
Here, $R_X$ denotes a retraction.
Skewon eliminates the iterative optimization previously used to determine the tangent direction; its practical implementation evaluates the polar factor using Newton-Schulz iterations \citep{solonko2026muon}.
Using a QR or polar retraction also avoids the explicit Cayley retraction, although this does not remove all cubic-cost matrix operations for square matrices.
We combine these insights, having structured parameter matrices and an optimizer effective in gradient-based learning, with the underlying low-dimensional structure in RL problems with high-dimensional observations.

\section{Environment Design for Continual Reinforcement Learning}

\begin{wrapfigure}{r}{0.35\linewidth}
    \centering
    \
    \includegraphics[width=\linewidth]{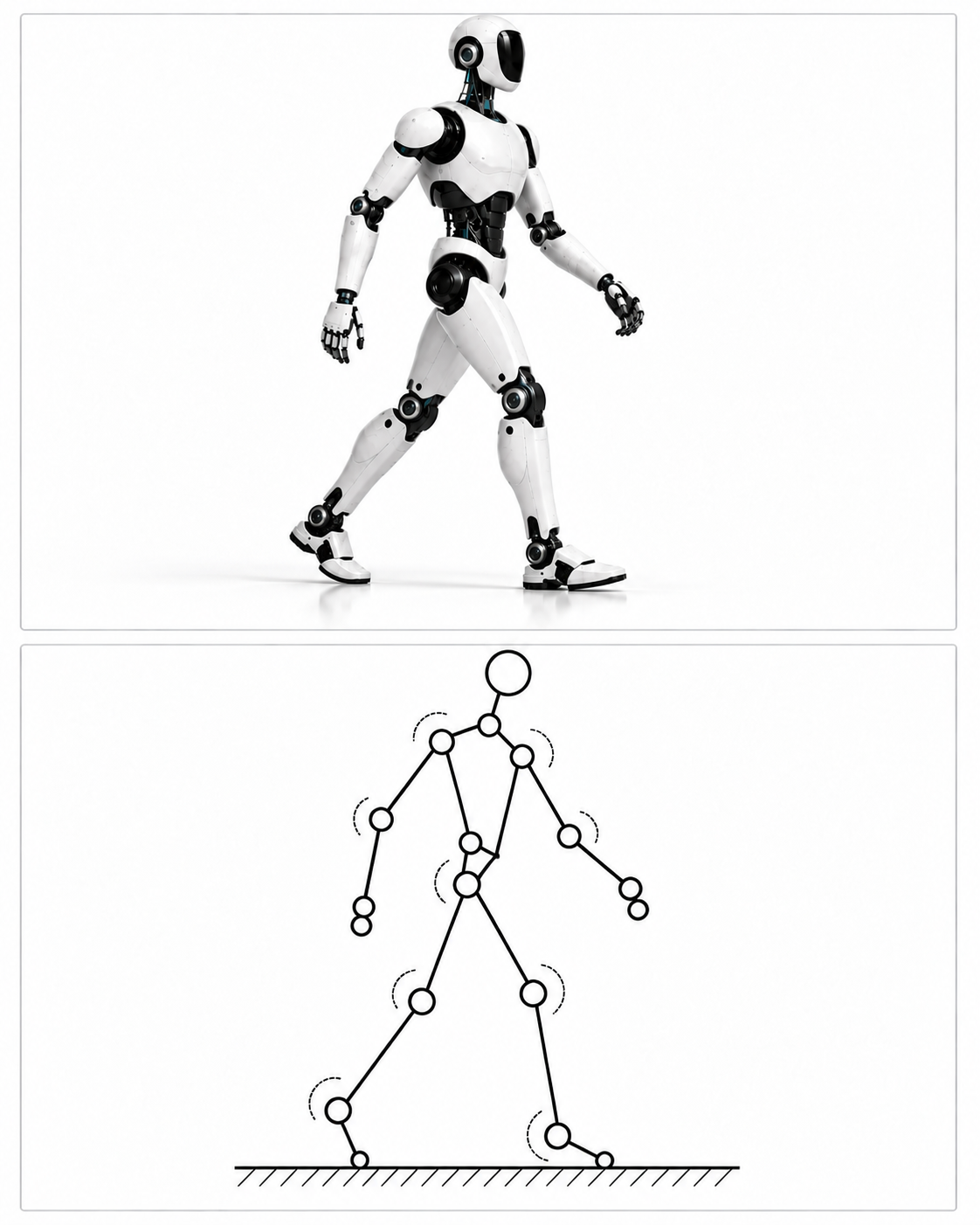}
    \caption{Suppose the agent's goal is to control a humanoid to walk. Top: a picture of the humanoid robot (high-dimensional). Bottom: a schematic of its pose denoting the underlying structure (low-dimensional) \protect\footnotemark.}
    \label{fig:humanoid_walk_example}
    \vspace{-1.5em}
\end{wrapfigure}
\footnotetext{Image generated by ChatGPT.}

We establish how AdamW \citep{Kingma2015AdamAM, loshchilov2017decoupled} can lead to loss of plasticity for control from high-dimensional observations.
We first introduce a general multi-task reinforcement learning setting.
Each task, indexed by $\tau$, is defined by the tuple
\begin{align*}
    \matM_{\tau}
    = \langle
    \matR^{d_s}, \matR^{d_a},
    (f_s^{\tau}, \Sigma_{\tau}),
    (\matR^{d_o}, f_o^{\tau}, \epsilon),
    r_{\tau}, \gamma, s_0
    \rangle,
\end{align*}
where $\matR^{d_s}$, $\matR^{d_a}$, and $\matR^{d_o}$ are the shared Euclidean state, action, and observation spaces, respectively, $\gamma \in [0,1)$ is the discount factor, and $s_0 \in \matR^{d_s}$ is the start state.
The state transition and observation functions, $
    f_s^{\tau} : \matR^{d_s} \times \matR^{d_a} \to \matR^{d_s}, f_o^{\tau} : \matR^{d_s} \to \matR^{d_o},
$
may be nonlinear and determine the dynamics and observations through
\begin{align*}
    s_{t+1} = & f_s^{\tau}(s_t,a_t) + \Sigma_{\tau} X_t, \;\; X_t \sim \matN(0,I_{d_s}),\\
    \qquad
    & o_t = f_o^{\tau}(s_t) + \epsilon Y_t, \;\; Y_t \sim \matN(0,I_{d_o}).
\end{align*}
where $\Sigma_{\tau} \in \matR^{d_s \times d_s}$ and $\epsilon \geq 0$ determine the process and observation noise, respectively, and the noise variables are independent across time and of one another.
The reward function $r_{\tau}: \matR^{d_s} \times \matR^{d_a} \to \matR$ specifies the reward for taking action $a_t$ in state $s_t$.

This setting models control from high-dimensional observations, with $d_o \gg d_s$.
For example, the state of a humanoid robot walking forward can be described by its joint positions, joint velocities, and location, whereas an image of the robot contains thousands or tens of thousands of pixels (Figure~\ref{fig:humanoid_walk_example}).
The first description is the underlying state, while the second is the observation available to the agent.
We consider policies that select actions from the current observation, $a_t \sim \pi(\cdot \mid o_t)$; a deterministic policy is a map $\pi:\matR^{d_o} \to \matR^{d_a}$.

For each task indexed by $\tau$, the agent maximizes the expected cumulative discounted reward:
\begin{equation*}
    J_{\tau}(\pi)
    = \matE \left[
    \sum_{t=0}^{\infty} \gamma^t r_{\tau}(S_t,A_t)
    \,\Big|\, S_0=s_0
    \right],
\end{equation*}
where the expectation is over trajectories generated by $\pi$ in $\matM_{\tau}$.
The corresponding state-value function is
$
    V_{\tau}^{\pi}(s)
    = \matE \left[
    \sum_{t=0}^{\infty} \gamma^t r_{\tau}(S_t,A_t)
    \,\Big|\, S_0=s
    \right].$
In our deep RL setting, the agent uses the on-policy PPO algorithm \citep{Schulman2017ProximalPO}, with a DNN policy and a DNN critic that estimates discounted returns from the agent's observations.
In the continual learning setup, the agent encounters the tasks $\matM_1,\matM_2,\ldots$ sequentially and carries its learned parameters across task changes.
We refer to a sequence of tasks as a chain.
Tasks may differ in their transition dynamics, observation maps, noise, or rewards, while sharing the same state, action, and observation spaces.
We also present intra-chain changes in the Jacobian norm as tasks change for two selected chains in Figure \ref{fig:lqr-within-chain}.
We also show its connection to anisotropy in the same figure.

This construction follows the rich-observation control perspective, in which low-dimensional latent dynamics are accessed through high-dimensional nonlinear observations \citep{mhammedi2020learning}.

\subsection{AdamW Causes Loss of Plasticity}

We specialize the above multi-task setting to LQR tasks \citep{anderson2007optimal, fazel2018global} by choosing linear state transitions and negative quadratic rewards:
\begin{align*}
    f_s^{\tau}(s,a)
    = \transmatrix_{\tau}s + \actionmatrix_{\tau}a, \hspace{2em}
    r_{\tau}(s,a)
    = -\left(
    s^{\top}\statermat_{\tau}s
    + a^{\top}\actionrmat_{\tau}a
    \right),
\end{align*}
where $\transmatrix_{\tau} \in \matR^{d_s \times d_s}$, $\actionmatrix_{\tau} \in \matR^{d_s \times d_a}$, $\statermat_{\tau} \in \matR^{d_s \times d_s}$ is symmetric positive semidefinite, and $\actionrmat_{\tau} \in \matR^{d_a \times d_a}$ is symmetric positive definite.
The observation map $f_o^{\tau}$ remains potentially nonlinear, allowing the agent to control the underlying LQR system from images.

\begin{figure}[t]
    \centering
    \begin{minipage}[t]{0.52\linewidth}
        \centering
        \includegraphics[width=\linewidth]{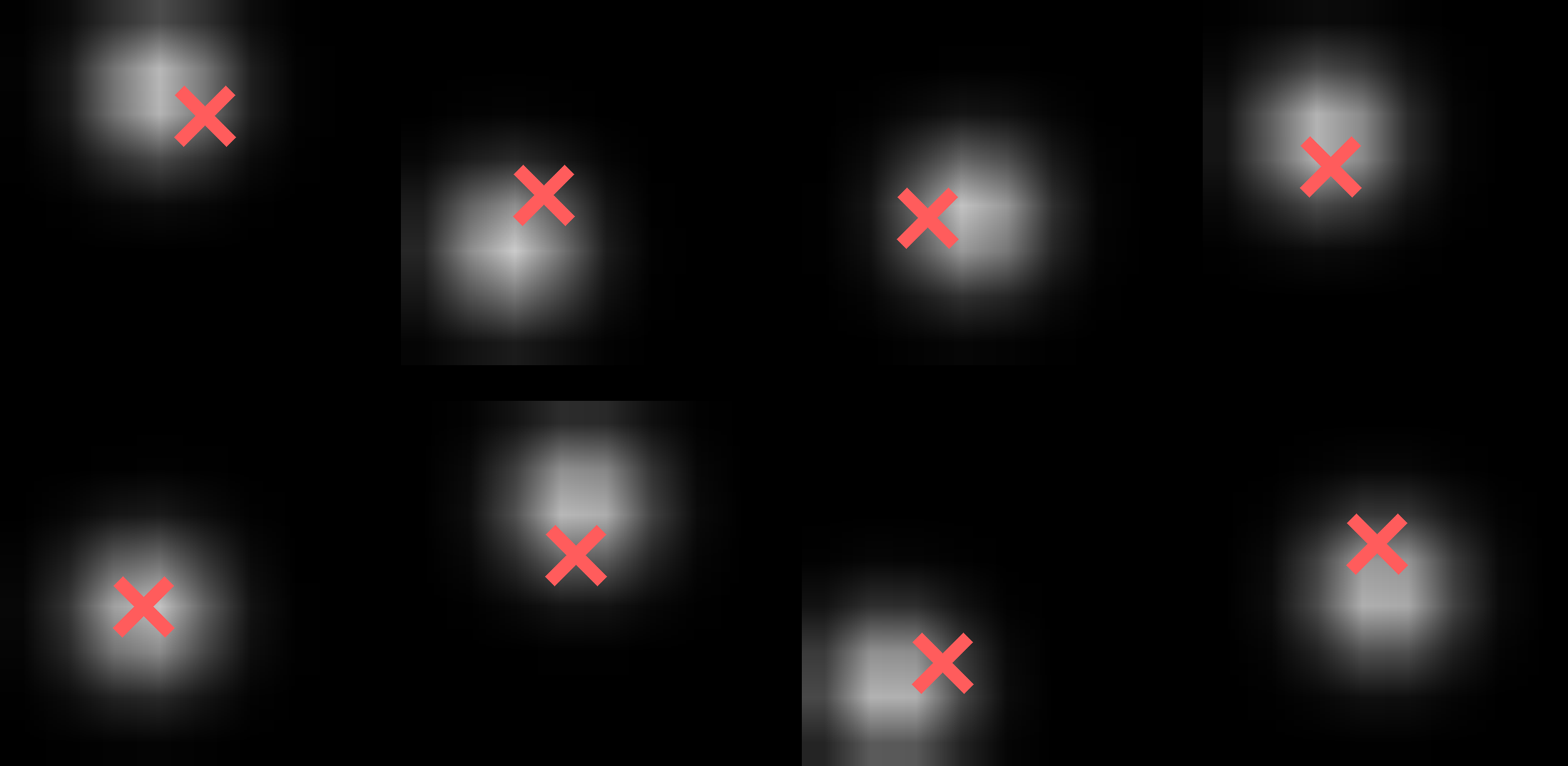}
        \caption{The agent has to move the 8 light blobs to perfectly and simultaneously align with their associated red cross marks with correlated 8-dimensional actions. We vary how the agent is rewarded and how the correlated actions affect the state ($\actionmatrix_{\tau}$) at each step in the chain.}
        \label{fig:blob_env}
    \end{minipage}\hfill
    \begin{minipage}[t]{0.35\linewidth}
        \centering
        \includegraphics[width=\linewidth]{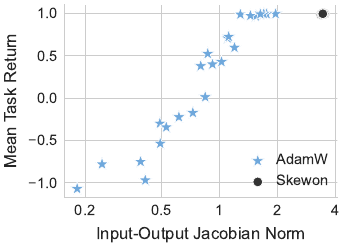}
        \caption{Mean return against the mean input--output Jacobian norm for 24 chains. We see that AdamW has lower performance on average while Skewon (all 24 overlapping) performs near optimally.}
        \label{fig:jac_scatter}
    \end{minipage}
    \vspace{-1.5 em}
\end{figure}

To compare AdamW and Skewon in this simplified continual learning setting, we use an environment with eight tiles, each containing a blob that the agent must bring to the target marked by an \textcolor{red}{X} (Figure~\ref{fig:blob_env}).
The two-dimensional displacements of the eight blobs from their targets form a $16$-dimensional state, while the action space is $8$-dimensional, so a single action component can influence multiple blobs.
The matrices $\transmatrix_{\tau}$ and $\actionmatrix_{\tau}$ determine how the blob positions and actions influence subsequent movement, analogous to strings coupling the blobs.
The agent receives a flattened image of this state with observation dimension $d_o=2^{13}$.
For each task $\tau$, we randomly sample the matrices determining the underlying dynamics while ensuring that the LQR problem remains solvable.

Choosing a simple LQR testbed allows us to simulate in JAX \citep{jax2018github, mcinroe2025pixelbrax} and present comprehensive hyper-parameter sweeps to compare AdamW and Skewon optimizers.
We train Skewon and AdamW agents across 24 chains of 21 tasks, selecting the best hyper-parameter configuration for each optimizer and chain from 12 settings evaluated across 3 seeds.
Figure \ref{fig:jac_scatter} plots mean return against the input-output Jacobian norm (Section \ref{sec:input-output}): Skewon maintains plasticity and a large Jacobian norm across all chains, while AdamW exhibits a log-linear relationship between the norm and mean task return.

\section{Skewon Mitigates Loss of Plasticity}

Despite hyper-parameter tuning and the use of layer normalization, reward normalization, L2 regularization, and Swish activations, AdamW still loses plasticity.
Skewon sustains learning and outperforms both AdamW and Parseval across all four continual locomotion variants (Figure~\ref{fig:continual-normalized}), demonstrating gains beyond the standard plasticity-preserving interventions evaluated here.
We present two examples of deep RL agents learning in simulation: locomotion tasks in MuJoCo environments \citep{Todorov2012MuJoCoAP} and manipulation tasks using robotic arms simulated using the ManiSkill framework \citep{taomaniskill3, xiang2020sapien}.
In both cases, the agent observes pixels, except that in the ManiSkill example it also has access to the robotic arm's pose, but it does not have access to privileged information such as the location of objects.
In both these scenarios the Skewon optimizer outperforms AdamW.

\subsection{MuJoCo Locomotion Tasks}

We compare Skewon with AdamW \citep{loshchilov2017decoupled}, Parseval \citep{chung2024parseval}, and, on Ant-Fluid, Muon \citep{liu2025muon} across four continual locomotion variants with changing dynamics.

\begin{enumerate}[leftmargin=*]
    \item \textbf{Ant-Friction:} task sequences for the ant environment with 15 tasks with varying friction coefficients which govern the contact forces between the ant legs and the floor. The friction coefficients are sampled from a bimodal distribution (similar to \citep{dohare2024loss}).

    \item \textbf{Ant-Fluid:} task sequences for the ant environment with 10 tasks in which the
    ant is immersed in a fluid, with density sampled uniformly from $[0.5, 1.0]$ while the
    friction coefficient continues to vary bimodally as above.

    \item \textbf{Humanoid-Actuator:} task sequences of the humanoid environment with 20 tasks
    with varying actuator gear scales, which multiply the torque each motor delivers for a
    given control signal. The scale is sampled from a bimodal distribution with bands
    $[0.2,0.3] \cup [2.4,2.5]$.

    \item \textbf{Humanoid-Joint-Damping:} task sequences of the humanoid environment with 20
    tasks with varying joint damping coefficients, which govern how strongly rotation about
    each joint is resisted. The coefficient is sampled from a bimodal distribution with bands
    $[2,8] \cup [40,80]$.
\end{enumerate}

We train on ten sampled task sequences per variant and report mean returns across sequences.
Each task lasts 5 million frames, and the agent is trained using PPO.
All methods use a CNN-based encoder with separate actor and critic heads.
We provide further implementation and hyper-parameter details in Section \ref{sec:mujoco_architecture}.
The CNN encoder ends with a feedforward layer followed by a tanh activation.
Training uses the standard PPO objective, including entropy regularization, together with the evaluated regularizers and no additional auxiliary objectives.

Hyper-parameters for Skewon, Parseval, and AdamW are tuned separately for Ant and Humanoid.
For AdamW, we tune weight decay, the entropy coefficient, the number of mini-batches, and the learning rate.
We also vary the encoder width.
We apply the recommended interventions for preserving plasticity from past work \citep{dohare2024loss, lyle2024disentangling, prakash2026spectral}: layer normalization, L2 regularization, reward normalization, and Swish activation \citep{ramachandran2017searching, elfwing2018sigmoid}.
Following these recommendations, AdamW and Skewon share the architecture, layer normalization, reward normalization, and activation function.

\begin{figure}[t]
  \centering
  \begin{subfigure}[t]{0.49\textwidth}
    \includegraphics[width=\linewidth]{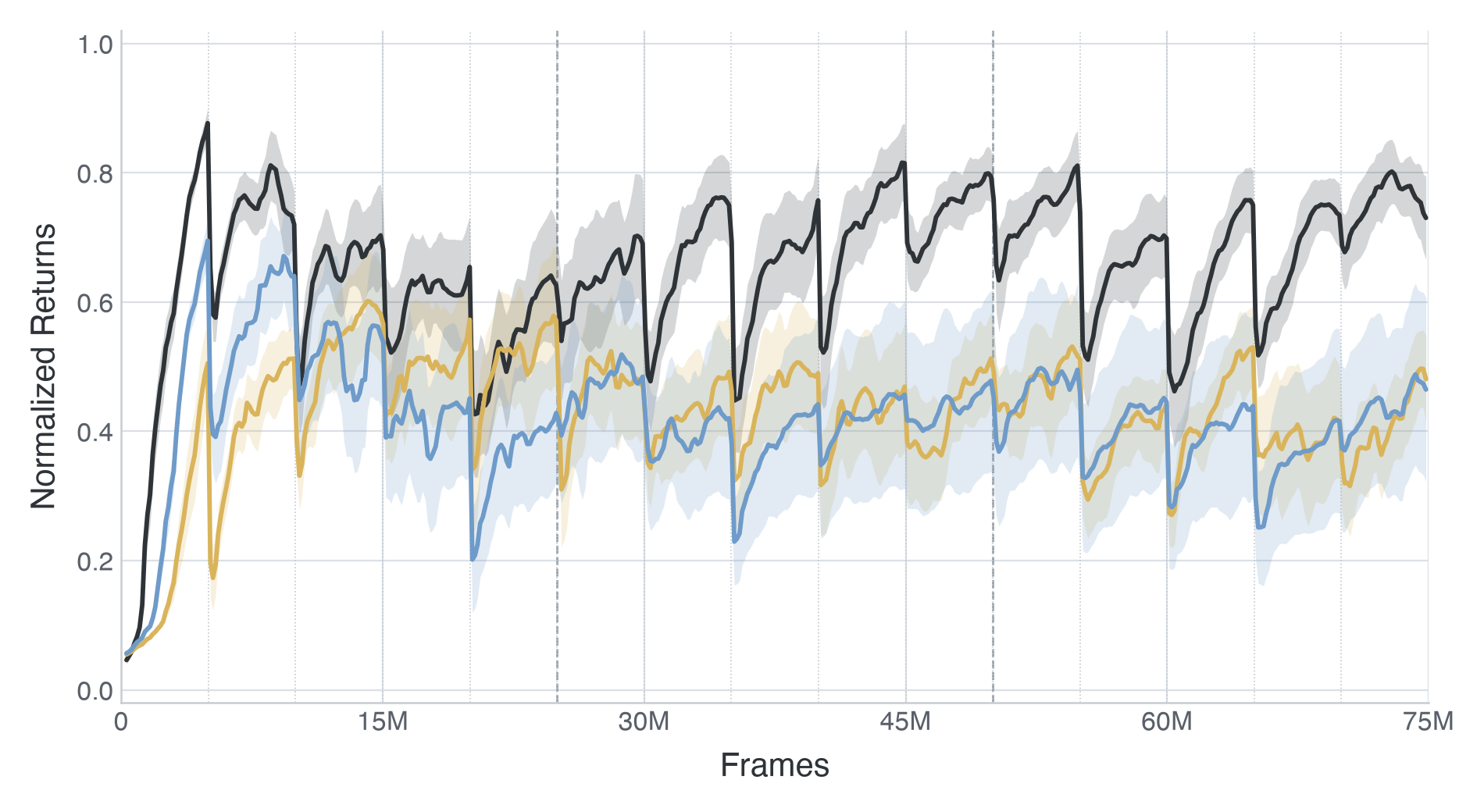}
    \caption{Ant-Friction, 15 tasks }
  \end{subfigure}
  \hfill
  \begin{subfigure}[t]{0.49\textwidth}
    \includegraphics[width=\linewidth]{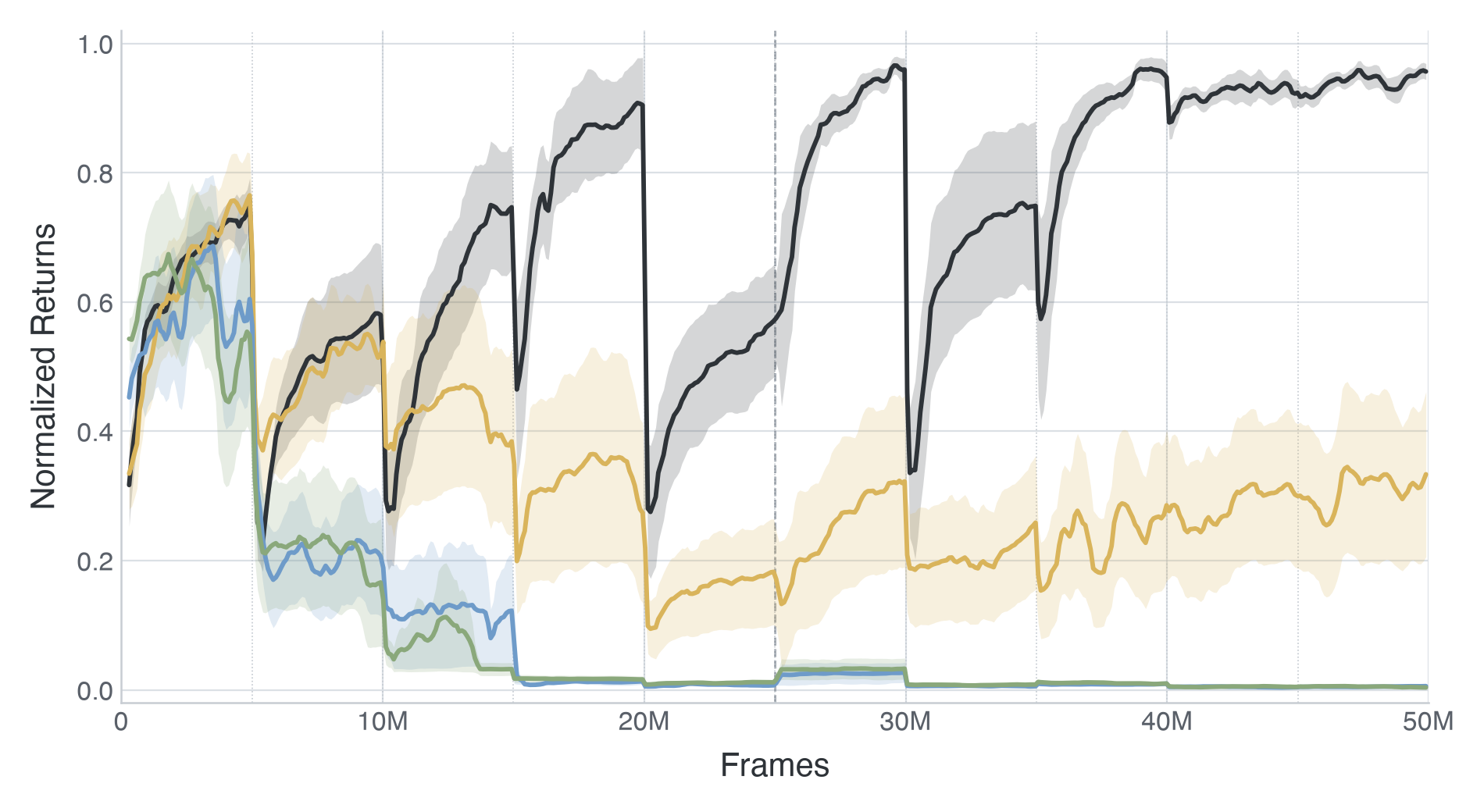}
    \caption{Ant-Fluid, 10 tasks }
  \end{subfigure}

  \vspace{0.6em}

  \begin{subfigure}[t]{0.49\textwidth}
    \includegraphics[width=\linewidth]{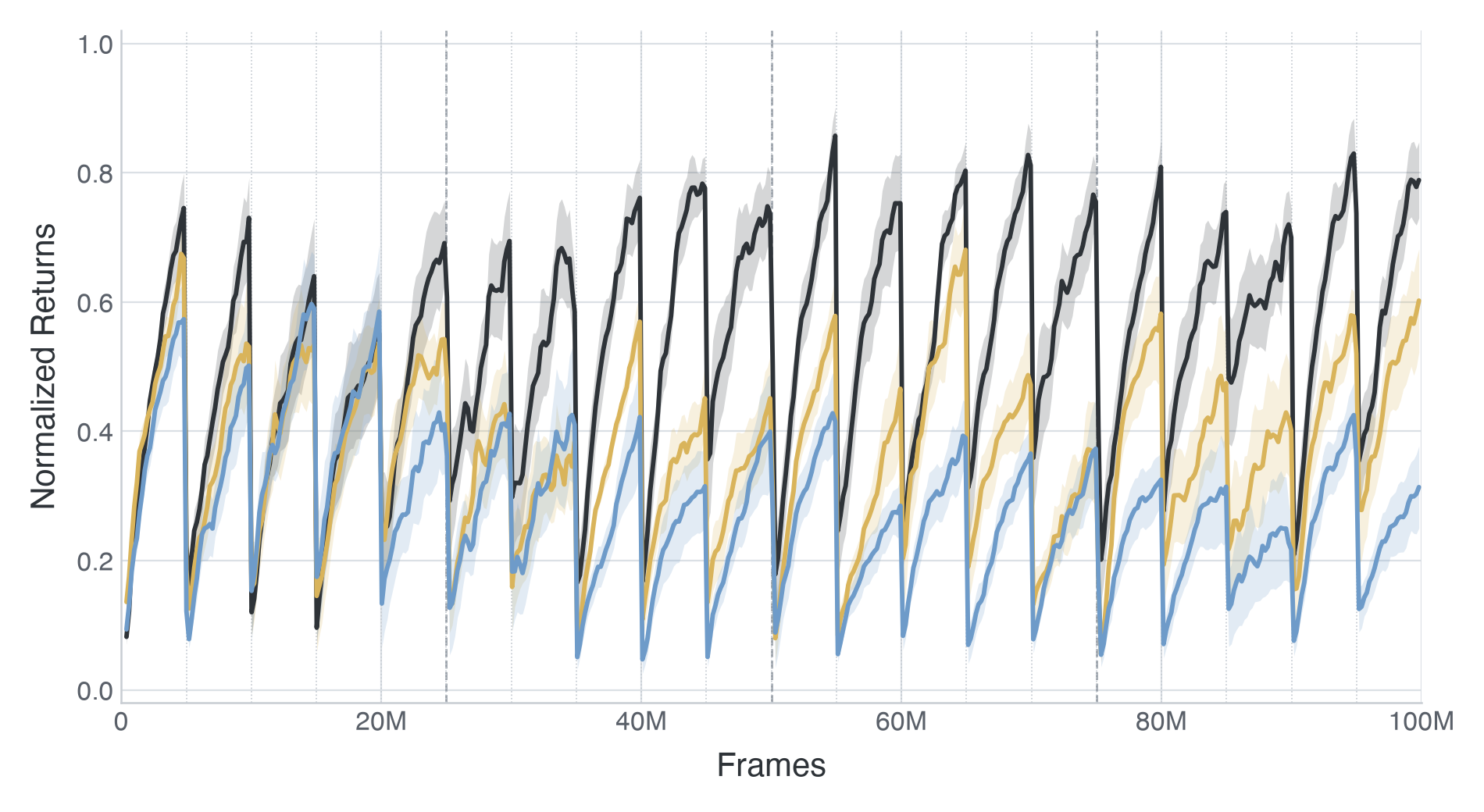}
    \caption{Humanoid-Actuator, 20 tasks}
  \end{subfigure}
  \hfill
  \begin{subfigure}[t]{0.49\textwidth}
    \includegraphics[width=\linewidth]{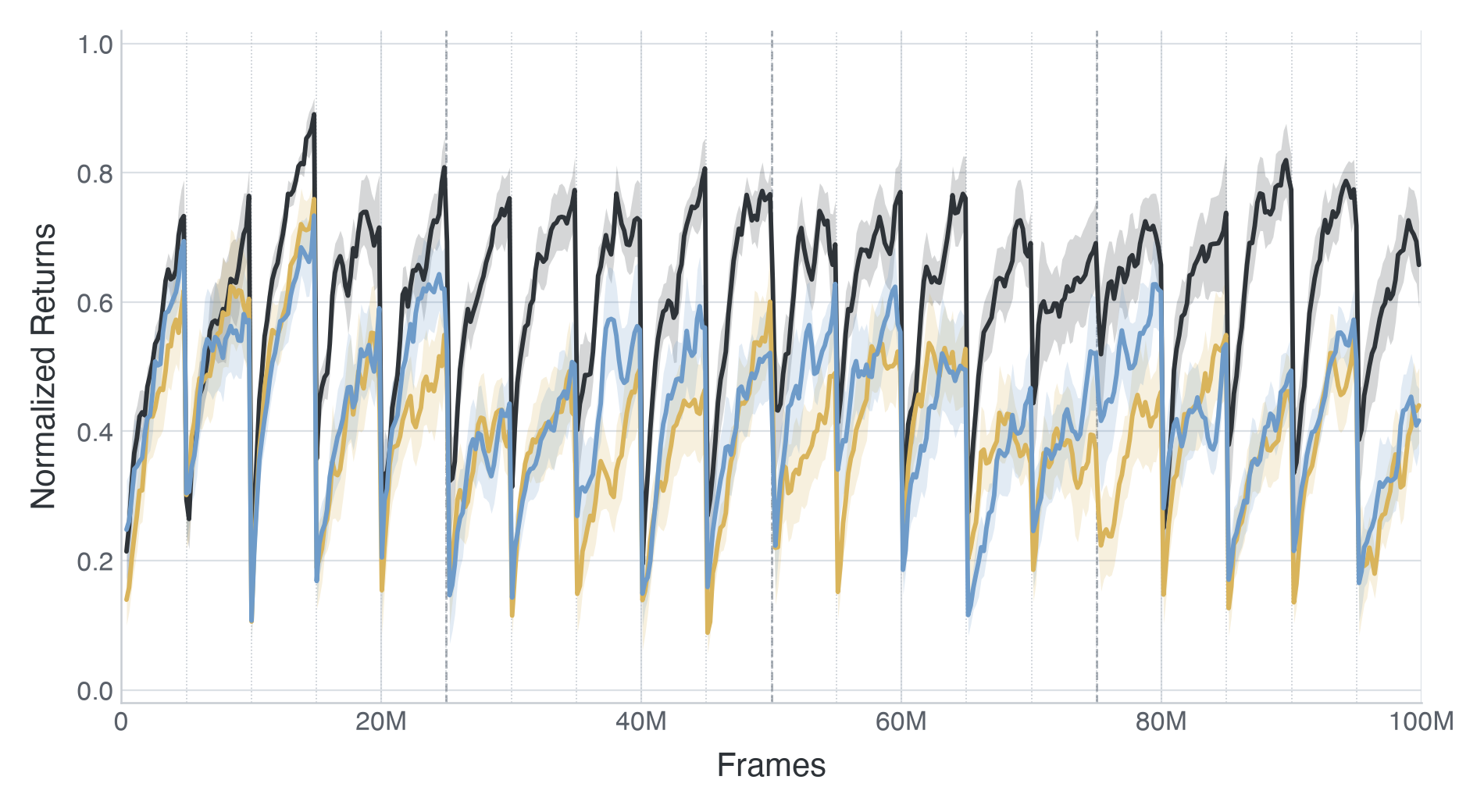}
    \caption{Humanoid-Joint-Damping, 20 tasks}
  \end{subfigure}

  \methodlegend

  \caption{%
    Mean normalized return across ten task sequences for each continual locomotion variant.
    Within each task, returns are rescaled to $[0,1]$ using the pooled minimum and maximum
    attained by the three methods, measuring relative performance on that task.
    All methods receive the same budget within a variant: $5$M frames per task and the same chain length. We compare Skewon against three baselines \citep{liu2025muon, chung2024parseval, Kingma2015AdamAM}. }
  \label{fig:continual-normalized}
  \vspace{-2em}
\end{figure}

Skewon's advantage persists despite tuning AdamW and applying the listed plasticity interventions (Figure~\ref{fig:continual-normalized}).
Across all four variants, Skewon pulls ahead of both baselines early in the chain and sustains its relative performance as tasks accumulate.
The separation is clearest on Ant-Fluid: AdamW's normalized return declines to near the pooled minimum ($0.010 \pm 0.003$ by the end of the chain), while Skewon maintains higher returns than both AdamW and Parseval.
On both humanoid variants, Skewon maintains its advantage at $95$--$100$M frames after $19$ dynamics changes, whereas AdamW and Parseval plateau or decline in normalized return.
This sustained performance is accompanied by stable Jacobian norms for Skewon and declining norms for AdamW and Parseval in the environments shown in Figure~\ref{fig:jacobian-norm}, supporting the connection between Jacobian behavior and plasticity studied in prior work \citep{hu2020provable, chung2024parseval, rosseau2026preserving}.

This also matches the observation we make in Section \ref{sec:input-output}.
Skewon takes $1.4\times$ to $2.0\times$ as much wall-clock time as AdamW, depending on the environment (Table~\ref{tab:throughput}).

\subsection{ManiSkill}

We evaluate Skewon and AdamW on continual manipulation with the SO-100 and Franka Panda arms, trained using PPO in ManiSkill environments \citep{taomaniskill3}.

The SO-100 arm learns five tasks sequentially: \textbf{Grasp}, establishing a stable grasp on a cube; \textbf{Place}, carrying and releasing it at a sampled table target; \textbf{Stack}, placing it on another cube; \textbf{Cup-Align}, depositing it inside a walled bin; and \textbf{Sort}, placing a cube or ball in its shape-assigned bin.
Sort requires identifying the held object from camera images, as its identity is excluded from the proprioceptive state.
The Franka Panda arm learns four tasks sequentially: \textbf{Grasp}, grasping and lifting a cube from the table; \textbf{Place}, carrying it to a sampled goal above the table and holding it there; \textbf{Stack}, releasing it onto another cube; and \textbf{Pyramid}, balancing it atop two adjacent base cubes.
For both arms, only Grasp begins with an empty gripper; subsequent tasks begin with the object held.
AdamW initially performs better on Grasp for both arms, but Skewon achieves higher success on the final task of each chain: $63\%$ versus $23\%$ on SO-100 Sort and $94\%$ versus $58\%$ on Panda Pyramid.

Muon also preserves plasticity better than AdamW on the SO-100 chain ($50\%$ versus $3\%$ on Cup-Align), but less than Skewon ($92\%$).

This reversal highlights Skewon's advantage in sustaining learning as the agent progresses through successive tasks.
Further task details are in Section \ref{sec:so100_task_description}.

Each task starts from the preceding task's final checkpoint, and Table \ref{tab:manipulation-scratch} has success rate results for independent training from scratch.
Skewon achieves higher success than AdamW and the Parseval regularized chain too on every task from Stack onward in both chains.
On SO-100 Cup-Align, AdamW and Skewon both achieve $0.81$ from scratch, but in the chain AdamW reaches only $0.03$ and Parseval $0.04$, compared with Skewon's $0.92$.
Enforcing orthogonality as a hard constraint therefore succeeds where regularizing towards it does not.
We test plasticity directly by fine-tuning chain checkpoints on PickBall, a held out task absent from the chain (Table~\ref{tab:heldout-probe}).
Fine-tuned with Adam, checkpoints from the Skewon chain reach $0.65$--$0.71$ success and checkpoints from the AdamW chain $0.06$--$0.13$.
Both are adapted with the same optimizer, so the difference is a property of the network each chain produced. 
Panda Pyramid provides complementary evidence of beneficial transfer: both scratch runs score zero, whereas sequential training achieves $0.94$ with Skewon and $0.58$ with AdamW.
All training details can be found in Section \ref{sec:maniskill_details}.
\begin{table}[t]
  \centering
  \footnotesize
  \setlength{\tabcolsep}{4pt}
  \begin{subtable}[t]{0.49\textwidth}
    \centering
    \begin{tabular}{lcccc}
      \toprule
      Task & AdamW & Skewon & Parseval & Muon \\
      \midrule
      Grasp     & $.70${\tiny$\pm.05$}          & $.64${\tiny$\pm.05$}          & $.69${\tiny$\pm.01$} & $\mathbf{.91}${\tiny$\pm.01$} \\
      Place     & $.75${\tiny$\pm.08$}          & $\mathbf{.92}${\tiny$\pm.04$} & $.73${\tiny$\pm.02$} & $.83${\tiny$\pm.02$}          \\
      Stack     & $.31${\tiny$\pm.11$}          & $\mathbf{.47}${\tiny$\pm.07$} & $.22${\tiny$\pm.03$} & $.35${\tiny$\pm.02$}          \\
      Cup-Align & $.03${\tiny$\pm.02$}          & $\mathbf{.92}${\tiny$\pm.04$} & $.04${\tiny$\pm.01$} & $.50${\tiny$\pm.02$}          \\
      Sort      & $.23${\tiny$\pm.14$}          & $\mathbf{.63}${\tiny$\pm.15$}          & $.25${\tiny$\pm.09$} & $.56${\tiny$\pm.02$} \\
      \bottomrule
    \end{tabular}
    \caption{SO-100, five tasks.}
    \label{tab:so100-chain}
  \end{subtable}
  \hfill
  \hfill
 \begin{subtable}[t]{0.49\textwidth}
    \centering
    \begin{tabular}{lccc}
      \toprule
      Task & AdamW & Skewon & Parseval \\
      \midrule
      Grasp   & $\mathbf{.92}${\tiny$\pm.04$} & $.73${\tiny$\pm.04$}          & $.74${\tiny$\pm.04$} \\
      Place   & $1.00${\tiny$\pm.00$}         & $.96${\tiny$\pm.04$}          & $1.00${\tiny$\pm.00$} \\
      Stack   & $.75${\tiny$\pm.06$}          & $\mathbf{.96}${\tiny$\pm.02$} & $.46${\tiny$\pm.02$} \\
      Pyramid & $.58${\tiny$\pm.08$}          & $\mathbf{.94}${\tiny$\pm.04$} & $.01${\tiny$\pm.01$} \\
      \bottomrule
    \end{tabular}
    \caption{ Franka Panda, four tasks.}
    \label{tab:panda-chain}
  \end{subtable}
  \caption{Success rates on two manipulation task chains (mean $\pm$ standard error over seeds). Each task starts from the preceding task's final checkpoint. Bold marks the highest success rate on a task. }
  \label{tab:manipulation-chains}
 \vspace{-2.5em}
\end{table}

\begin{wraptable}{r}{0.50\linewidth}
  \vspace{-\intextsep}
  \centering
  \footnotesize
  \setlength{\tabcolsep}{4pt}
  \begin{tabular}{llccc}
    \toprule
    Chain & Continual & \multicolumn{3}{c}{Chain position} \\
    \cmidrule(lr){3-5}
    checkpoint & optimizer & Stack & Cup-Align & Sort \\
    \midrule
    Skewon & Adam   & $.69${\tiny$\pm.04$} & $.65${\tiny$\pm.08$} & $.71${\tiny$\pm.08$} \\
    Skewon & Skewon & $.65${\tiny$\pm.04$} & $.65${\tiny$\pm.06$} & $.56${\tiny$\pm.10$} \\
    AdamW  & Adam   & $.13${\tiny$\pm.10$} & $.13${\tiny$\pm.04$} & $.06${\tiny$\pm.06$} \\
    \bottomrule
  \end{tabular}
  \caption{Adaptation to a held-out task. Each checkpoint of the SO-100 continual chain is
    fine-tuned on PickBall, a task absent from the chain, and we report success rates. Columns are the chain position from which the checkpoint was taken. }
  \label{tab:heldout-probe}
  \vspace{-1em}
\end{wraptable}

\section{Gram-Preserving Skewon for Continual VLA Fine-Tuning}

We next demonstrate that the benefits of constraining parameter matrices extend from simulated reinforcement learning to continual fine-tuning of pretrained VLA models on a physical robot.
VLAs use images and natural language instructions for robotic control \citep{kim2024openvla, intelligence2025pi_, shukor2025smolvla, nvidia2025grootn1} and are commonly fine-tuned for specific tasks and embodiments \citep{kim2025fine}.
Pretrained weights need not satisfy $W^\top W = I$, so imposing orthonormality would alter the learned model.
We instead introduce \textbf{Gram-Skewon}, which preserves each weight matrix's initial Gram matrix $G_0 = W^\top W$ and hence its singular values during adaptation.
We demonstrate its effectiveness by continually fine-tuning SmolVLA \citep{shukor2025smolvla} on a chain of five tasks.

\subsection{Gram-Preserving Skewon}

Let $W \in \matR^{m \times n}$ with $m \ge n$ denote one trainable weight matrix of the pretrained
model, written in tall form (wide matrices are transposed, as in our Stiefel implementation).
Write $\skewop(X) = \tfrac{1}{2}(X - X^\top)$, let $\Skew(m)$ be the skew-symmetric $m \times m$ matrices,
and let $\msign(X) = UV^\top$ for the SVD $X = U \Sigma V^\top$ be the matrix sign (orthogonal polar
factor), computed by a Polar-Express iteration \citep{amsel2026the} so that no inverse or eigendecomposition
is ever formed.
We extend the Stiefel constraint used by Skewon \citep{solonko2026muon} to the Gram-preserving manifold:
\begin{equation}
  \mathcal{M}_{G_0} \;=\; \bigl\{\, W \in \matR^{m \times n} \;:\; W^\top W = G_0 \,\bigr\},
  \qquad G_0 \succ 0 \;\; (n \times n),
  \label{eq:gram-manifold}
\end{equation}
with $G_0$ derived once from the pretrained weight.
Stiefel is the special case $G_0 = I$.
Therefore, given the Euclidean gradient direction $\matG$, our goal is to solve the following problem:
\begin{equation}
  Y^\star \;=\; \operatorname*{arg\,min}_{Y \in \Skew(m),\; \|Y\|_2 \le 1} \; \langle \matG,\, YW \rangle
  \;=\; -\,\msign\!\bigl( \skewop(\matG W^\top) \bigr),
  \qquad \Delta W \;=\; \eta\, Y^\star W .
  \label{eq:gskewon-step}
  \vspace{-0.5em}
\end{equation}
To this effect we introduce Algorithm \ref{alg:gskewon}, which is similar to Algorithm 1 by \citet{solonko2026muon} for the Stiefel constraint.
The derivation is provided in Section \ref{sec:gram-skewon-derivation}.

\subsection{Real-World Experiments}

We continually fine-tune SmolVLA, with nearly 100 million tunable parameters, on five manipulation tasks using the physical SO-101 arm.
Unlike the preceding RL experiments, adaptation uses demonstrations collected with a teleoperator leader arm through behavior cloning.
The tasks are: \textbf{Pick}, grasping and lifting a cube; \textbf{Place}, releasing it on a black target disc; \textbf{Stack}, placing it on a blue cube; \textbf{Cup}, depositing it inside a blue cup; and \textbf{Sort}, placing a specified coloured cube into a red or green cup according to the language instruction.
Only Pick begins without a grasped cube.
Sort introduces six combinations of cube colour and destination, requiring language to disambiguate the goal for the same visual scene.
These tasks are illustrated in Figure \ref{fig:real_world}.

Across both methods, the only difference is the optimizer, and both are trained using behavior cloning \citep{shukor2025smolvla, cadene2026lerobot}.
Behavior cloning uses teleoperated demonstrations pairing camera images, joint states, and language instructions with demonstrated actions.
SmolVLA predicts chunks of 50 actions, and fine-tuning minimises the distance to demonstrated chunks without rewards.
Gram-Skewon outperforms AdamW on Stack, Cup Align, and Sort.
Gram-Skewon takes $2.03\times$ as much training time per task on average.

Gram-Skewon forgets earlier tasks somewhat more than AdamW: after the final stage, the action mean absolute error on the first task is $7.88^{\circ}$ against $4.34^{\circ}$, while both optimizers fit the current task equally well (Table~\ref{tab:mae-triangle}).

\begin{table}[t]
\centering

\begin{tabular}{lcccccc}
\toprule
& \multicolumn{3}{c}{AdamW} & \multicolumn{3}{c}{Gram--Skewon} \\
\cmidrule(lr){2-4}\cmidrule(lr){5-7}
Task & Trials & Success & Rate & Trials & Success & Rate \\
\midrule
Pick      & 50 & 23 & 46.0\%          & 50 & 25 & \textbf{50.0\%} \\
Place     & 40 & 39 & \textbf{97.5\%} & 40 & 36 & 90.0\%          \\
Stack     & 50 & 6  & 12.0\%          & 40 & 15 & \textbf{37.5\%} \\
Cup Align & 40 & 32 & 80.0\%          & 40 & 38 & \textbf{95.0\%} \\
Sort      & 60 & 22 & 36.7\%          & 60 & 37 & \textbf{61.7\%} \\
\midrule
Overall   & 240 & 122 & 50.8\%        & 230 & 151 & \textbf{65.7\%} \\
\bottomrule
\end{tabular}
\caption{Real-world success rates on the five tasks, using per-stage checkpoints. Each row reports the checkpoint saved at the end of that task's training stage. The table therefore measures how well each task is learned at its position in the chain, and retention of earlier tasks is reported separately in Table~\ref{tab:mae-triangle}. }
\label{tab:real-world-success}
\vspace{-2em}
\end{table}

\section{Discussion}

Our results support a methodological claim: for continual control from pixels, plasticity is better preserved by enforcing orthogonality in the optimizer by restricting the matrix geometry compared to regularization.
AdamW loses plasticity despite the normalization and regularization interventions recommended in prior work \citep{dohare2024loss, lyle2024disentangling, chung2024parseval}.
Parseval performs no better than AdamW on the later tasks of the manipulation and MuJoCo task chains.
Skewon mitigates loss of plasticity for up to 100 million frames, and checkpoints from its chain adapt to a held-out task far better than AdamW checkpoints.
Gram-Skewon extends the constraint to pretrained networks by preserving the Gram matrix $W^{\top} W$ of each weight matrix, and improves SmolVLA's final-task success from $36.7\%$ to $61.7\%$ on the physical SO-101 arm.
Our Jacobian measurements are correlational and consistent with the connection between network sensitivity and plasticity studied in prior work \citep{lewandowski2025learning, rosseau2026preserving}; a theoretical account of how orthogonality and Gram preservation shape the input-output Jacobian is left to future work.

\section*{AI Use Statement}
We used large language models (LLMs) as assistive tools in four ways. First, we used them to help write and debug parts of the code for our experiments. Second, we used them to improve the grammar, clarity, and readability of the manuscript. Third, we used them to check our mathematical proofs for errors. Fourth, we used them to poulate the hyper-parameters we swept over. All research ideas, the methodology, the experimental design, the analysis, and the conclusions are entirely the authors' own. Every piece of LLM-assisted content, including code, text, and proof feedback, was reviewed and verified by the authors. The authors take full responsibility for the content of this paper.

\section*{Ethics Statement}
All authors have read and adhere to the ICLR Code of Ethics. This work does not involve human subjects, and no personally identifiable or sensitive information was collected or used. All datasets used are publicly available and were used in accordance with their respective licenses and terms of use. We are not aware of any direct harmful applications of this work. As with most machine learning methods, however, it could be misused or could reflect biases present in the underlying data, and we encourage responsible use and further evaluation before deployment in high-stakes settings. The authors declare no conflicts of interest or sponsorship that could have influenced the results of this work.

\section*{Reproducibility Statement}
We have made every effort to ensure our results are reproducible. The proposed method is described in Sections of the paper, and the full experimental setup, including model architectures, hyperparameters, training procedures, and evaluation protocols. Complete proofs and the assumptions behind our theoretical results appear in Appendix \ref{sec:gram-skewon-derivation}. Anonymized source code, with scripts to reproduce the main experiments, is included in the supplementary materials and will be released publicly upon publication.

\bibliography{iclr2027_conference}
\bibliographystyle{iclr2027_conference}

\appendix
\section{Experimental Details of LQR Experiments}
\label{sec:lqr_exp_details}

This appendix specifies how the LQR tasks of Section~\ref{sec:input-output} are constructed, how they vary along a chain, and the training protocol behind Figure~\ref{fig:jac_scatter}.
Throughout, $d_s = 16$, $d_a = 8$, $d_o = 2^{13}$, $\gamma = 0.99$, and every episode lasts $100$ steps.

\subsection{Dynamics}
\label{sec:lqr_dynamics}

Each task uses the linear transition $f_s^{\tau}(s,a) = \transmatrix_{\tau} s + \actionmatrix_{\tau} a$ with process noise $\Sigma_{\tau} X_t$.
The transition matrix is the discretization $\transmatrix_{\tau} = \exp(A_{\tau}\,\delta)$, $\delta = 0.1$, of a continuous-time drift $A_{\tau} = V_{\tau}  \text{Block Diagonal}(B_1, \ldots, B_{d_s/2}) V_{\tau}^{\top}$, where $V_{\tau}$ is a random orthogonal matrix and each $2 \times 2$ block $B_i = \begin{psmallmatrix} \sigma_i & \omega_i \\ -\omega_i & \sigma_i \end{psmallmatrix}$ has eigenvalues $\sigma_i \pm \mathrm{i}\,\omega_i$ with $\omega_i \sim \mathcal U[0.5, 5]$.
Since $A_{\tau}$ is a normal matrix, its spectrum is exactly the set of block eigenvalues, so stability is controlled directly by the decay rates $\sigma_i$.
The actuation matrix $\actionmatrix_{\tau}$ is a random point on $\St(d_s, d_a)$, so the eight action components push along eight orthonormal state directions, each of which moves several blobs at once.
Therefore, we refer to this as the blobs being attached by ``strings''.
The process noise is $\Sigma_{\tau} = 0.1\, U \operatorname{diag}(\lambda) U^{\top}$ with $U$ random orthogonal and eigenvalues $\lambda_i$ log-uniform on $[1/4, 4]$; the observation noise is $\epsilon = 0$.
The state is confined to the ball $\|s - s^{\star}_{\tau}\| \leq 10$ about the task goal $s^{\star}_{\tau}$ defined below, by rescaling any state that leaves it, so the cost of an uncontrolled unstable mode remains bounded.

\subsection{Rewards and Goals}
\label{sec:lqr_rewards}

Each task has a goal state $s^{\star}_{\tau}$ and a feed-forward action $v_{\tau}$, and the reward is the negative quadratic cost in the error coordinates,
\begin{equation*}
    r_{\tau}(s, a) = -\Big( (s - s^{\star}_{\tau})^{\top} \statermat_{\tau} (s - s^{\star}_{\tau}) + (a - v_{\tau})^{\top} \actionrmat_{\tau} (a - v_{\tau}) \Big),
\end{equation*}
with $\statermat_{\tau} = U \operatorname{diag}(q) U^{\top}$ and $\actionrmat_{\tau} = 0.1\, \rho_{\tau} U' \operatorname{diag}(\varrho) U'^{\top}$ for random orthogonal $U, U'$, eigenvalues $q_i, \varrho_i$ log-uniform on $[1/4, 4]$, and a task-type dependent effort-price multiplier $\rho_{\tau}$.
The goal is always reachable: given $v_{\tau}$ we set $s^{\star}_{\tau} = (I - \transmatrix_{\tau})^{-1} \actionmatrix_{\tau} v_{\tau}$, the state that the constant action $v_{\tau}$ holds in equilibrium, so that $(I - \transmatrix_{\tau}) s^{\star}_{\tau} = \actionmatrix_{\tau} v_{\tau}$ exactly.
In error coordinates the problem is the original LQR problem, so the optimal policy is $a = v_{\tau} - K_{\tau}(s - s^{\star}_{\tau})$ with $K_{\tau}$ the gain of the discounted discrete-time algebraic Riccati equation for $(\transmatrix_{\tau}, \actionmatrix_{\tau}, \statermat_{\tau}, \actionrmat_{\tau})$, which we use as the reference in all normalized returns \citep{bertsekas2017dynamic}.
Every episode starts from $s_0 \sim \mathcal N(s^{\star}_{\tau}, I_{d_s})$, drawn independently for each of the $512$ parallel environments.

Despite being a fairly complex definition of an environment it has two benefits:
\textbf{1} it is solvable analytically and we can obtain the optimum returns analytically as well,
\textbf{2)} the dynamics are stable meaning that the state does not appraoch very large values in finite time.
This is so because it is a long studied model in control theory \citep{anderson2007optimal}.

\subsection{How Tasks Vary Along a Chain}
\label{sec:lqr_task_variation}

A chain alternates two task types, $\matM_1, \matM_2, \ldots = \mathrm{F}, \mathrm{H}, \mathrm{F}, \mathrm{H}, \ldots$, chosen so that the optimal input-output gain of the policy is driven down and back up at every hop.
This also mimics a bimodal distribution of task parameters \citep{dohare2024loss}.
\textbf{H-tasks} (``must control'') have one unstable block, $\sigma_i = +0.3$ for a randomly chosen $i$ (doubling time of about $23$ steps) and $\sigma_j \sim -\mathcal U[0.05, 1.5]$ for the others, effort price $\rho_{\tau} = 0.1$, and $v_{\tau} = 0$, so $s^{\star}_{\tau} = 0$.
Feedback is essential: the optimal cost is about $2\%$ of that of a constant policy, $\|K_{\tau}\| \approx 3.1$, and the closed-loop spectral radius is $0.82$--$0.92$.
\textbf{F-tasks} (``fluid'') have a heavily damped plant, $\sigma_j \sim -\mathcal U[20, 30]$ for every block (spectral radius $0.12$), nominal effort price $\rho_{\tau} = 1$, and a feed-forward action $v_{\tau} = |v|\, u_{\tau}$ with $u_{\tau}$ a random unit vector.
Because the state decays by itself, feedback buys almost nothing ($\|K_{\tau}\| \approx 0.2$) while holding the goal against the damping requires a constant output of magnitude $|v|$: a task of low input sensitivity and large output magnitude, the regime of a legged robot pushing through drag.
The H-task that follows is the opposite regime, and a policy that arrives still emitting the F-task's constant drives the unstable plant into the boundary of the state ball, where the return no longer depends on the action.
Within a chain the H-plant and the F-plant are each drawn once and reused, so the only quantity that changes from one F-task to the next is the push $v_{\tau}$; this isolates the magnitude $|v|$ as the single knob that sets the difficulty of the hop.

We vary $|v|$ in two ways.
In the \emph{fixed} chains every F-task uses the same magnitude, $|v| \in \{2.75, 3, 3.25, 3.5, 3.75, 4\}$.
In the \emph{random} chains the magnitude of each F-task is drawn independently as $|v| \sim \mathcal U[0.5\,\bar v, 1.5\,\bar v]$ around a nominal $\bar v \in \{1.25, 1.5, \ldots, 4\}$ with spacing $0.25$, refined to spacing $0.125$ over $[2.125, 3.375]$ where AdamW transitions from recovering to trapped.
\textbf{This gives $6 + 18 = 24$ chains per optimizer}, and $3$ seeds per chain; Figure~\ref{fig:jac_scatter} shows one point per chain averaged over 3 seeds.

\subsection{Observations}
\label{sec:lqr_observations}

The observation map $f_o^{\tau}$ renders the state as a flat vector of $2^{13}$ pixels.
The $16$ state coordinates are paired into $8$ tiles of $8 \times 8$ pixels; tile $j$ contains a Gaussian blob of width $0.3$ (in tile coordinates $[-1, 1]^2$) centred at $\big(0.7 \tanh((s - s^{\star}_{\tau})_{2j}/2),\, 0.7 \tanh((s - s^{\star}_{\tau})_{2j+1}/2)\big)$, so the goal is the centre of every tile and the $\tanh$ keeps the blob inside the tile at the boundary of the state ball.
The $512$ foreground pixels are repeated under a fixed $4$-block Hadamard sign code, giving $2048$ signal pixels, and the remaining $6144$ pixels ($75\%$ of the input) are background at value $0.5 + 0.2\,z_t$ with one $z_t \sim \mathcal U[-\sqrt 3, \sqrt 3]$ per frame shared by all background pixels.
The network receives the flattened vector with no spatial structure.
Rendering the blobs relative to the goal matters: in absolute coordinates the $\tanh$ saturates at typical goals ($\|s^{\star}_{\tau}\| \approx 3$--$10$) and the state becomes unobservable exactly where it must be regulated.

\subsection{Training Protocol}
\label{sec:lqr_training}

Both agents are two-hidden-layer MLPs of width $128$ with LayerNorm and swish after each hidden layer, separate actor and critic, and a linear output head; the actor's log standard deviation is a bounded global parameter.
PPO uses $600$ iterations per task with $512$ environments, $4$ epochs of $16$ minibatches, clip $0.2$, GAE $\lambda = 0.95$, value coefficient $0.5$, entropy coefficient $0.01$, and per-group gradient clipping.
All mitigations are on for both optimizers: reward normalization by the running standard deviation of the discounted return, a regenerative $\ell_2$ penalty pulling the LayerNorm affine parameters to their initialization, $\ell_2$ of $10^{-2}$ on both output heads, decoupled weight decay, and a floor of $-2$ on the log standard deviation.
Under Skewon the hidden weight matrices of both networks are constrained to the Stiefel manifold while biases, LayerNorm parameters, output heads and the log standard deviation are trained with AdamW.

Hyper-parameters are chosen per chain.
For each nominal $|v|$ we run a $10$-task sweep ($5$ hops, $3$ seeds) and select the configuration with the fewest hops on which the training score fails to reach $0.8$, breaking ties by mean H-task score and then by iterations to reach $0.8$.
The AdamW grid is learning rate $\{3\cdot10^{-5}, 10^{-4}, 3\cdot10^{-4}\} \times$ weight decay $\{10^{-4}, 10^{-2}\} \times \beta_1 \in \{0.9, 0.5\}$ ($12$ configurations; extended to $54$ with weight decay $10^{-3}$, $\beta_1 = 0.75$ and LayerNorm penalty $10^{-3}$ for the fixed chains), and the Skewon grid is manifold learning rate $\{10^{-3}, 3\cdot10^{-3}\} \times$ momentum $\{0.5, 0.9\}$ ($4$ configurations).
For the random chains the sweep is run on seeds $3$--$5$ and the chain on seeds $0$--$2$, so the winner is selected on different draws of $|v|$ than it is evaluated on.
AdamW's winner was learning rate $10^{-4}$ with $\beta_1 = 0.5$ in $18$ of the $24$ cells; Skewon's was learning rate $10^{-3}$ with momentum $0.9$ in every cell.

The normalized return $(\mathcal R - \mathcal R_0)/(\mathcal R^{\star} - \mathcal R_0)$, where $\mathcal R^{\star}$ is the return of the Riccati policy and $\mathcal R_0$ that of the feed-forward action with no feedback, evaluated on $256$ deterministic episodes at the end of the task; under ths sclaing $1$ is optimal and $0$ is the constant policy.
The input-output Jacobian norm is $\|\partial \pi(o)/\partial o\|_F$ of the actor mean, averaged over $32$ observations from the policy's own rollout for $3$ seeds of the chain.

We therefore measure conditioning directly, through the condition number of the input-output Jacobian.
Writing $J(x) = \partial F(x; W_1, \ldots, W_L) / \partial x \in \mathbb{R}^{d_a \times d_o}$ and
$\sigma_1(x) \geq \cdots \geq \sigma_{d_a}(x) > 0$ for its non-zero singular values, we report
$\kappa(J) = \sigma_1 / \sigma_{d_a}$, averaged over a batch of observations drawn from the task.
The action dimension is much smaller than the observation dimension, so $J$ is wide and its remaining $d_o - d_a$ singular values vanish identically; $\kappa$ is thus the condition number of $J$ restricted to its row space, equivalently $\kappa(J) = \sqrt{\kappa(J J^\top)}$.
\citet{Saxe2014ExactST} introduce dynamical isometry as the condition that these singular values concentrate near unity, and \citet{pennington2017resurrecting} compute the entire spectrum of $J$ and show that networks satisfying this condition train orders of magnitude faster.
\citet{pmlr-v80-xiao18a} condition the Jacobian singular values to improve image classification accuracy using DNNs, and \citet{rosseau2026preserving} apply this to continual learning, relating plasticity to the anisotropy of the empirical neural tangent kernel \citep{Jacot2018NeuralTK} and using isometry as a tractable surrogate for it.
We report $\kappa$ and $\|J\|_F$ because the two measure different things: $\|J\|_F$ is a magnitude, which a rescaling of the weights changes without altering the function the network computes, whereas $\kappa$ is invariant to that rescaling and is the standard measure of ill-conditioning.
We measure $\kappa$ on the end-to-end map rather than layer by layer, since constraining each $W_l$ to the Stiefel manifold fixes its singular values at unity by construction and so cannot discriminate between a chain that retains plasticity and one that does not, while the composition remains free because of the activation derivatives $D_l(x)$.

Continuous actions. The policy $\pi : \mathbb{R}^{d_o} \to \mathbb{R}^{d_a}$ outputs the action, and $J(o) = \partial \pi(o) / \partial o$ has singular values $\sigma_1 \geq \cdots \geq \sigma_{d_a}$ with left singular vectors $u_1, \ldots, u_{d_a} \in \mathbb{R}^{d_a}$. For a unit action direction $u$, the first-order response of the action component $u^{\top}\pi(o)$ to the observation is $\|J(o)^{\top}u\|$. For $\varepsilon \in (0,1)$ we call
$$N_{\varepsilon}(o) = \mathrm{span}\{\, u_i : \sigma_i(J(o)) \leq \varepsilon\,\sigma_1(J(o)) \,\}$$
the $\varepsilon$-insensitive subspace of the action space: every unit $u \in N_{\varepsilon}(o)$ has a response at most $\varepsilon$ times that of the most responsive direction. Since
$$\kappa(J(o)) = \frac{\max_{\|u\|=1}\|J(o)^{\top}u\|}{\min_{\|u\|=1}\|J(o)^{\top}u\|},$$
$N_{\varepsilon}(o)$ is non-trivial exactly when $\kappa(J(o)) \geq 1/\varepsilon$. In Figure 7, $\kappa(J)$ rises from about $4$ to about $90$ under AdamW while $\sigma_1$ stays nearly constant, so by the end of the chain there is an action direction along which the policy responds about ninety times more weakly than along its most responsive direction.

% preamble: \usepackage{graphicx} \usepackage{subcaption}
\begin{figure}[t]
  \centering
  \begin{subfigure}[t]{0.32\textwidth}
    \centering
    \includegraphics[width=\linewidth]{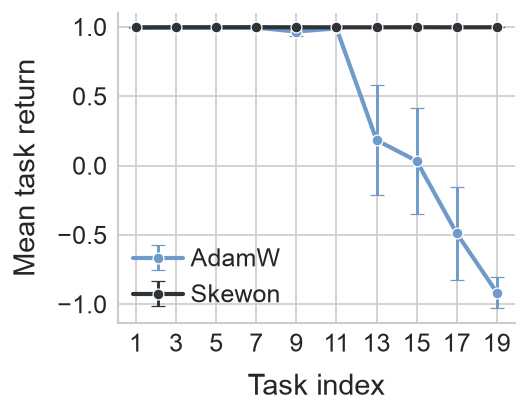}
    \caption{Chain 1 return.}
    \label{fig:lqr-v1to5-return}
  \end{subfigure}
  \hfill
  \begin{subfigure}[t]{0.32\textwidth}
    \centering
    \includegraphics[width=\linewidth]{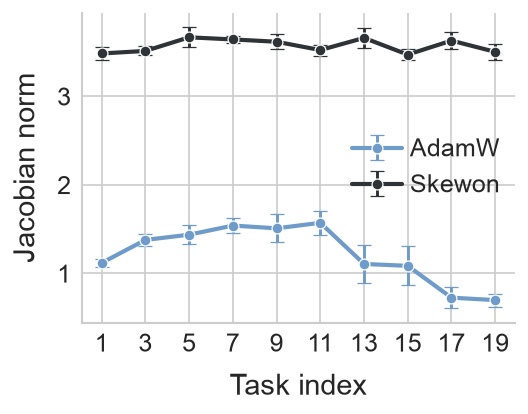}
    \caption{Chain 1 Jacobian norm.}
    \label{fig:lqr-v1to5-jacnorm}
  \end{subfigure}
  \hfill
  \begin{subfigure}[t]{0.32\textwidth}
    \centering
    \includegraphics[width=\linewidth]{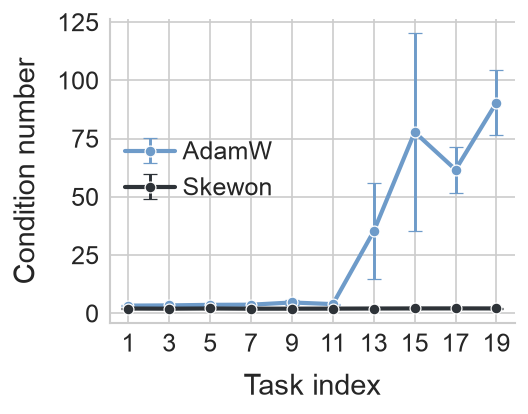}
    \caption{Chain 1 condition number.}
    \label{fig:lqr-v1to5-cond}
  \end{subfigure}

  \vspace{0.6em}

  \begin{subfigure}[t]{0.32\textwidth}
    \centering
    \includegraphics[width=\linewidth]{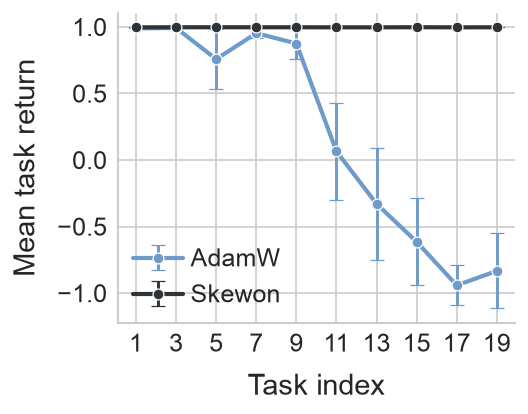}
    \caption{Chain 2 return.}
    \label{fig:lqr-v2to5-return}
  \end{subfigure}
  \hfill
  \begin{subfigure}[t]{0.32\textwidth}
    \centering
    \includegraphics[width=\linewidth]{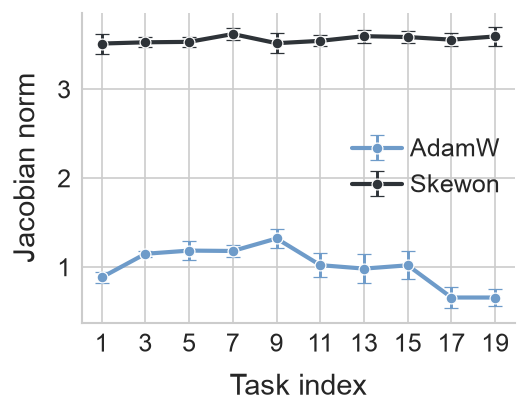}
    \caption{Chain 2 Jacobian norm.}
    \label{fig:lqr-v2to5-jacnorm}
  \end{subfigure}
  \hfill
  \begin{subfigure}[t]{0.32\textwidth}
    \centering
    \includegraphics[width=\linewidth]{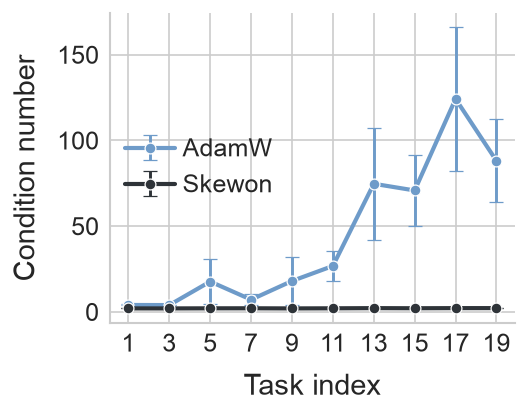}
    \caption{Chain 2 condition number.}
    \label{fig:lqr-v2to5-cond}
  \end{subfigure}

    \caption{ Within-chain behaviour on the LQR gain-cycle benchmark with \textbf{AdamW} and \textbf{Skewon},
    for two chains, one per row. Left: normalised task return, where $0$ is a zero-feedback policy
    and $1$ the LQR optimum. Middle: Frobenius norm of the input-output Jacobian. Right: its
    condition number $\kappa(J) = \sigma_1 / \sigma_{d_a}$ over the $d_a$ non-zero singular values.
    Both Jacobian quantities use a fixed observation set shared across tasks; the task index runs
    over the evaluated tasks only; points are means over six seeds with standard-error bars. For AdamW, the
    norm rises and then falls, its decrease coinciding with the collapse in return around task
    $11$, but it falls only $2.3\times$ and $2.0\times$ from its peak, a change a uniform rescaling
    of $J$ would also produce. The condition number is $3.3$ and $4.0$ at the first evaluated task
    and $90.5$ and $88.1$ at the last, a rise of $27$ and $22$ times; across both chains every task
    with return above $0.96$ has $\kappa \leq 4.7$ and every task below it has $\kappa \geq 7.1$.
    }
  \label{fig:lqr-within-chain}
\end{figure}

\section{Experimental Details of MuJoCo-continual Experiments}
\label{sec:mujoco_architecture}

All four variants share one architecture, one PPO configuration and one task schedule; the four methods differ only in which matrices are constrained and in how those matrices are updated.
Observations are $84 \times 84$ RGB renders of the MuJoCo scene, simulated with the spring backend, with an action repeat of $4$ and the last $4$ frames stacked channel-wise, so the policy input is $84 \times 84 \times 12$.
The encoder is a convolutional trunk followed by a CRATE feed-forward block of width $512$ \citep{yu2023white, tiwari2022effects}, a linear projection and a $\tanh$ output scaled by $0.5$; actor and critic are separate two-hidden-layer heads of the same CRATE form.
There is LayerNorm after every feedforward layer.
Pixels are normalised inside the network, and the actor's log standard deviation is a state-dependent parameter initialised at $-2$ and clamped to $[-5, -1.4]$.

Each task runs for $5$ million frames and a chain segment for $25$ million, so the Ant-Fluid chains are $10$ tasks over $50$ million frames, Ant-Friction $15$ tasks over $75$ million, and the two humanoid variants $20$ tasks over $100$ million.
PPO collects $10$ steps from each of $128$ environments per iteration, giving a batch of $1280$ transitions split into $32$ minibatches of $40$ for each of $4$ epochs, with clip $0.1$, GAE $\lambda = 0.95$, discount $0.99$, value coefficient $0.5$, entropy coefficient $0$, and gradient clipping at $0.05$.
Learning rates are constant; no annealing is used anywhere.
Every chain warm-starts each segment from the final checkpoint of the previous one, and each chain is warm-started from a base trained with its own optimizer.

The three methods are distinguished by their treatment of six matrices: the encoder's CRATE block and its linear projection, both $512 \times 512$, and the hidden matrices of the actor and critic heads.
Under Skewon these six are constrained to the Stiefel manifold and updated by the closed-form retraction of Section~\ref{sec:retraction_steifel}, while biases, LayerNorm parameters and the output heads are trained with AdamW.
Under Parseval the same six matrices are left unconstrained but carry the orthogonality penalty of \citet{chung2024parseval}, with the output heads excluded as in that work; the penalty is width-normalised against a reference width of $64$.
Under AdamW all matrices including those six are trained with decoupled weight decay and no constraint.

Under Muon the actor and critic hidden matrices are updated by Muon \citep{jordan2024muon},
which orthogonalises the momentum with a five-step Newton--Schulz iteration before applying it,
while the encoder's CRATE block and linear projection are left unconstrained and trained with
AdamW; Muon therefore acts on four of the six matrices rather than all six.

In all three cases the encoder and the remaining parameters are trained with AdamW at the base learning rate, so the comparison isolates the treatment of the six matrices rather than the optimizer as a whole.

Hyper-parameters were selected on the two Ant variants and transferred unchanged to the humanoid variants, with the single exception of the base learning rate, which is lowered from $5 \cdot 10^{-5}$ to $3 \cdot 10^{-5}$ for the humanoid because the higher value is unstable there.
For the two ant variants we ablate the frame stack: $\{2,3,4\}$, action repeats: $\{4,5,8\}$, Gradient clipping: $\{0.01, 0.02, 0.05\}$.
For the AdamW variant we tried different weight decays: $\{10^{-5}, 10^{-3}, 5 \times 10^{-4}, 10^{-4} \}$.
Table~\ref{tab:mujoco_hparams} lists the values that matter for the comparison; every entry is identical across all ten sequences of a variant.

\begin{table}[h]
  \centering
  \begin{tabular}{lcccc}
    \toprule
    & Skewon & Parseval & AdamW & Muon \\
    \midrule
    \multicolumn{5}{l}{\emph{Shared}} \\
    Frame stack                         & \multicolumn{4}{c}{$4$} \\
    Action repeat                       & \multicolumn{4}{c}{$4$} \\
    Parallel environments               & \multicolumn{4}{c}{$128$} \\
    Rollout length                      & \multicolumn{4}{c}{$10$} \\
    Batch size                          & \multicolumn{4}{c}{$1280$} \\
    Minibatch size ($32$ minibatches)   & \multicolumn{4}{c}{$40$} \\
    Update epochs                       & \multicolumn{4}{c}{$4$} \\
    Gradient clipping                   & \multicolumn{4}{c}{$0.05$\,$^{\ast}$} \\
    Base learning rate (ant)            & \multicolumn{4}{c}{$5 \cdot 10^{-5}$} \\
    Base learning rate (humanoid)       & \multicolumn{4}{c}{$3 \cdot 10^{-5}$} \\
    \midrule
    \multicolumn{5}{l}{\emph{Method-specific}} \\
    Constrained-matrix learning rate    & $10^{-3}$          & ---                & ---                & --- \\
    Encoder manifold learning rate      & $5 \cdot 10^{-4}$  & $5 \cdot 10^{-4}$  & ---                & --- \\
    Muon learning rate                  & ---                & ---                & ---                & $3 \cdot 10^{-3}$ \\
    Newton--Schulz steps                & ---                & ---                & ---                & $5$ \\
    Momentum                            & $0$                & $\beta_1 = 0.9$    & $\beta_1 = 0.9$    & $\beta = 0.95$ (Nesterov) \\
    Weight decay                        & $10^{-4}$\,$^{\dagger}$ & $10^{-4}$     & $10^{-4}$          & $10^{-4}$\,$^{\ddagger}$ \\
    Parseval penalty coefficient        & ---                & $10^{-3}$          & ---                & --- \\
    Penalty target scale                & ---                & $2.0$              & ---                & --- \\
    Penalty reference width             & ---                & True (64 base)     & ---                & --- \\
    \bottomrule
  \end{tabular}
  \caption{Hyper-parameters for the MuJoCo-continual experiments. Entries above the rule are shared
    by all four methods and all four variants; entries below it apply only to the method that uses
    them. Muon is run on the Ant-Fluid variant only.
    {$\ast$} the Muon-updated matrices carry their own gradient clip of $1.0$ in place of the
    shared value.
    {$\dagger$} it applies only to the unconstrained parameters, since the constrained matrices are
    on the Stiefel manifold by the retraction and are not decayed.
    {$\ddagger$} it applies only to the parameters outside the Muon group; the Muon update itself is
    run with no decay.}
  \label{tab:mujoco_hparams}
\end{table}

\begin{table}[h]
  \centering
  \begin{tabular}{llccc}
    \toprule
    Variant & Method & SPS & Wall-clock (h) & Slowdown \\
    \midrule
    \multirow{3}{*}{Ant-Friction}
      & AdamW    & $1699$ & $4.10$ & $1.00\times$ \\
      & Parseval & $1664$ & $4.19$ & $1.02\times$ \\
      & Skewon   & $842$  & $8.26$ & $2.02\times$ \\
    \midrule
    \multirow{3}{*}{Humanoid-Joint-Damping}
      & AdamW    & $1618$ & $4.31$ & $1.00\times$ \\
      & Parseval & $1397$ & $5.25$ & $1.16\times$ \\
      & Skewon   & $1185$ & $5.88$ & $1.37\times$ \\
    \bottomrule
  \end{tabular}
  \caption{\textbf{Training throughput}, measured on a single H100 over one $25$ million frame chain segment
    and averaged over all runs of each variant. SPS is environment steps per second; slowdown is
    relative to AdamW on the same variant. The constrained update costs one matrix sign evaluation
    per constrained matrix per iteration, which is more expensive on the ant, where rendering and
    physics are cheaper and the optimizer is a larger share of the step.}
  \label{tab:throughput}
\end{table}

\begin{figure}[t]
  \centering
  \begin{subfigure}[t]{0.49\textwidth}
    \includegraphics[width=\linewidth]{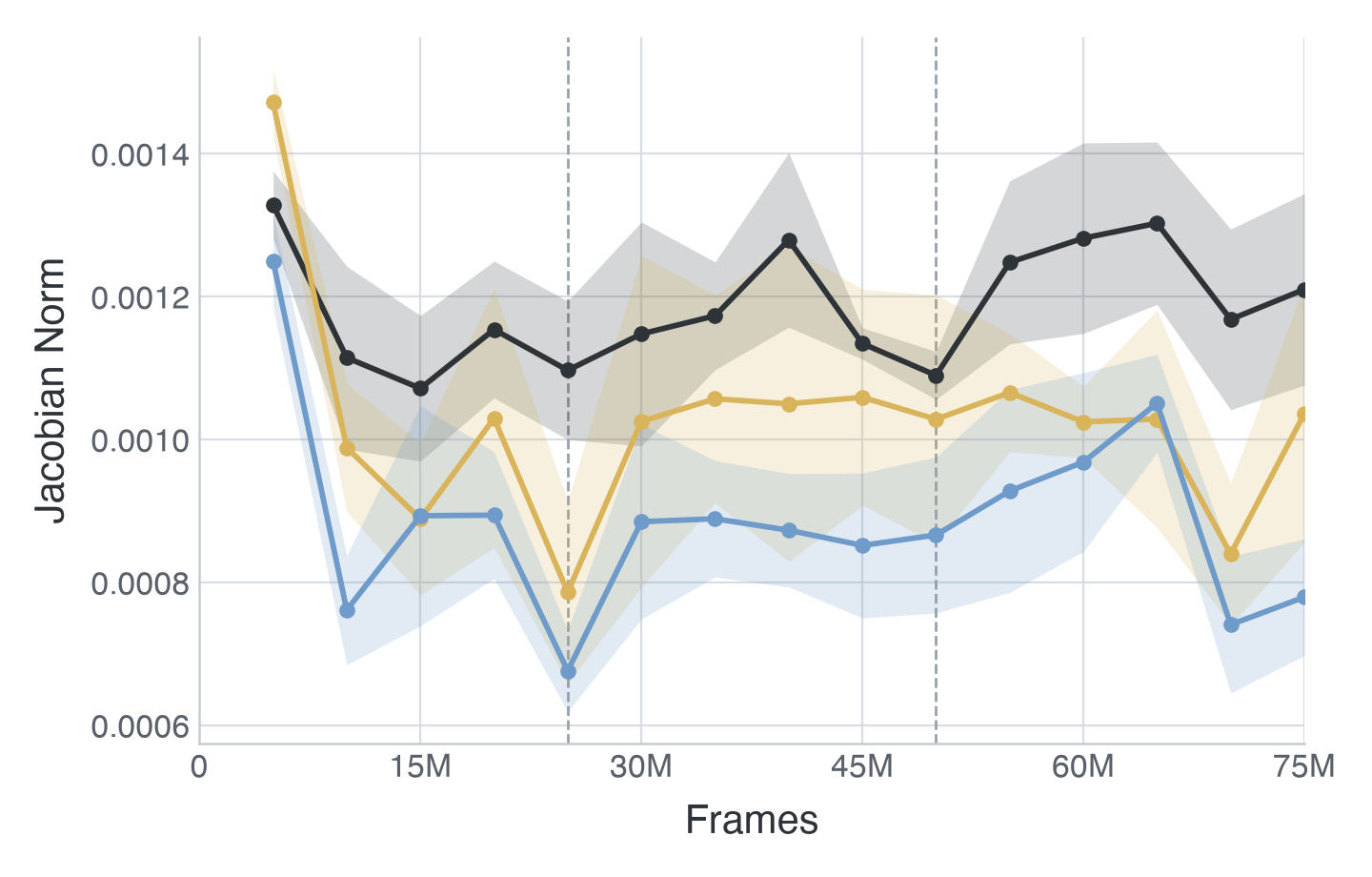}
    \caption{Ant-Friction, 15 tasks}
    \label{fig:jac-friction}
  \end{subfigure}
  \hfill
  \begin{subfigure}[t]{0.49\textwidth}
    \includegraphics[width=\linewidth]{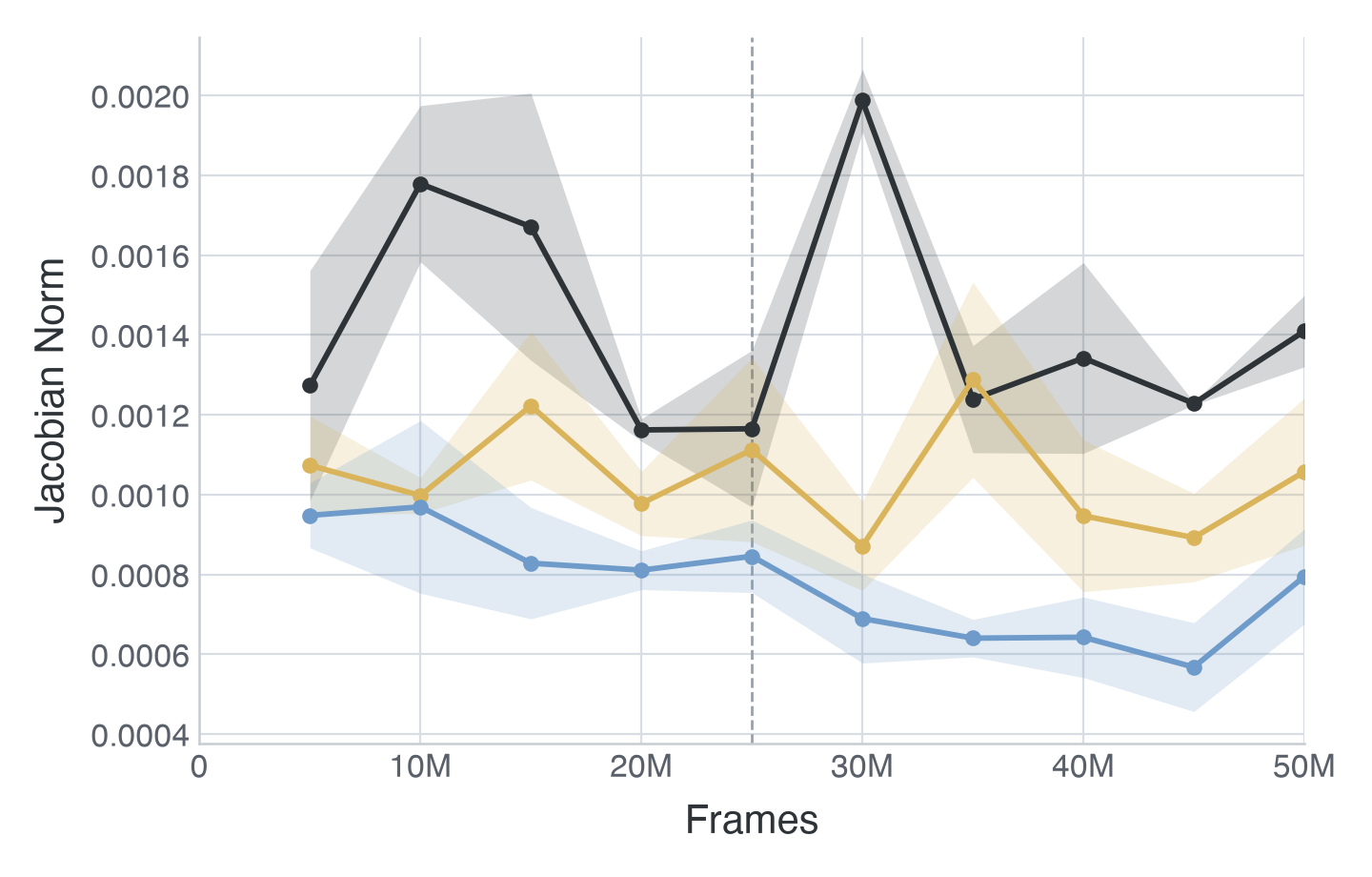}
    \caption{Ant-Fluid, 10 tasks}
    \label{fig:jac-fluid}
  \end{subfigure}

  \methodlegend

  \caption{%
    Frobenius norm of the input--output Jacobian $\|J\|_F = \|\partial F/\partial x\|_F$ of the
    policy, measured at the start of every task from on-policy rollouts under that task's own
    dynamics coefficients ($256$ samples per checkpoint, five sequences per method, mean $\pm$ one
    standard error). Dashed vertical lines mark the $25$M-frame training segments. Skewon is the
    only method whose Jacobian norm does not contract over the chain, retaining $0.91\times$ its
    initial value on Ant-Friction and growing to $1.11\times$ on Ant-Fluid, against
    $0.70\times$ / $0.99\times$ for Parseval and $0.62\times$ / $0.84\times$ for AdamW. The ordering here matches the ordering of
    retained return in Figure~\ref{fig:continual-normalized} on an independently measured quantity.}
  \label{fig:jacobian-norm}
  \vspace{-1.5em}
\end{figure}

\section{Experimental Details of ManiSkill Experiments}
\label{sec:maniskill_details}

Both manipulation chains are simulated in ManiSkill~3 \citep{taomaniskill3} on the SAPIEN engine \citep{xiang2020sapien} and trained with the same PPO implementation and the same network form as the locomotion experiments, so the only differences from Section~\ref{sec:mujoco_architecture} are the observation space, the control mode and the task schedule.
The policy sees rendered camera images together with a purely proprioceptive state vector; no privileged information about object or goal position enters the state, so every quantity the policy conditions on is available on a real arm.
For the SO-100 the observation is two camera views, one fixed and one wrist-mounted, in \texttt{rgb+segmentation} mode alongside the six joint encoders, and control is joint-target delta position.
For the Panda the observation is a single base camera in \texttt{rgb} mode alongside an eighteen-dimensional proprioceptive state, and control is joint delta position.
The encoder is the same convolutional trunk with a CRATE block, a linear projection and a $\tanh$ output scaled by $0.5$; the image and state branches are fused by concatenation, and actor and critic are separate CRATE heads.

Each rung of a chain is trained for $10$ million frames and warm-started from the final policy of the previous rung, so the observation and action interfaces are identical along a chain and a checkpoint loads without modification.
The SO-100 chain is five tasks, grasp, place, stack, cup-align and sort, and the Panda chain is four, grasp, place, stack and pyramid.
We report four seeds per method on the SO-100 chain and three on the Panda chain, and success is the fraction of evaluation episodes in which the task is completed at any point in the episode.
The from-scratch controls in Table~\ref{tab:manipulation-chains} use an identical configuration but train each task from random initialisation with no warm start.

As in the locomotion experiments the methods differ only in the treatment of the encoder's CRATE block and projection and the hidden matrices of the two heads.
Under Skewon these are constrained to the Stiefel manifold and updated by the closed-form retraction; under AdamW they are unconstrained and trained with decoupled weight decay.
The remaining parameters are trained with AdamW at the base learning rate in both cases.
One task-level exception is made to the shared configuration: the entropy coefficient is lowered from $0.01$ to $0.003$ on the Panda pyramid task for both methods, because at $0.01$ the policy entropy diverges on that task and neither method learns it.
Table~\ref{tab:maniskill_hparams} lists the values that matter for the comparison.
Under Parseval the same matrices are left unconstrained and instead carry the orthogonality
penalty of \citet{chung2024parseval}, $\lambda \sum_W (n_{\mathrm{ref}}/n)^2 \lVert G_W - sI
\rVert_F^2$, where $G_W$ is the smaller of $WW^\top$ and $W^\top W$ and $n$ its width, with
$\lambda = 10^{-3}$, target scale $s = 2$ and reference width $n_{\mathrm{ref}} = 64$.
The penalised set is the Skewon-constrained set with the output heads removed, as in that work,
and those matrices are initialised orthogonal and scaled by $\sqrt{s}$ so the penalty starts at
zero and the regulariser maintains the property rather than establishing it.

\subsection{Task Descriptions}
\label{sec:so100_task_description}

The five tasks with the SO 100 arm are described in detail below:
\begin{enumerate}
    \item \textbf{Grasp:} the arm must reach a cube resting on the table and close its
      gripper on it, succeeding when a stable grasp is established. This is the only task
      in the chain that begins with an empty gripper.

    \item \textbf{Place:} the episode begins with the cube already grasped, and a goal
      marker is sampled at a random position on the table. The arm must carry the cube to
      the marker and release it there, succeeding when the cube comes to rest within a
      small distance of the goal.

    \item \textbf{Stack:} a second cube is placed on the table at the sampled target and the
      arm must stack the carried cube on top of it. Success requires both precision, since
      the supporting surface is small, and stability, since the tower must not topple after
      release. The base cube is visible only in the camera images and is not included in the
      proprioceptive state.

    \item \textbf{Cup-align:} the flat goal marker of the place task is replaced by a walled
      bin, and the arm must deposit the grasped cube inside it. Success requires the cube to
      lie within the opening and below the rim once released, so the arm must clear the walls
      rather than approach the goal along the table surface.

    \item \textbf{Sort:} each episode presents either a cube or a ball, held at the start, and
      two fixed bins of different colours are placed on the table, one assigned to each shape.
      The identity of the held object is withheld from the state vector, so the policy must
      infer which object it is holding from the camera images alone and carry it to the
      matching bin.
\end{enumerate}

\begin{figure}[t]
  \centering
  \begin{subfigure}[t]{0.192\textwidth}
    \includegraphics[width=\linewidth]{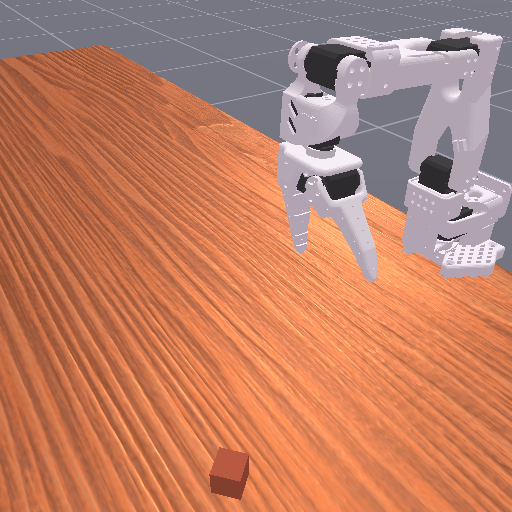}
    \caption{Grasp}
  \end{subfigure}\hfill
  \begin{subfigure}[t]{0.192\textwidth}
    \includegraphics[width=\linewidth]{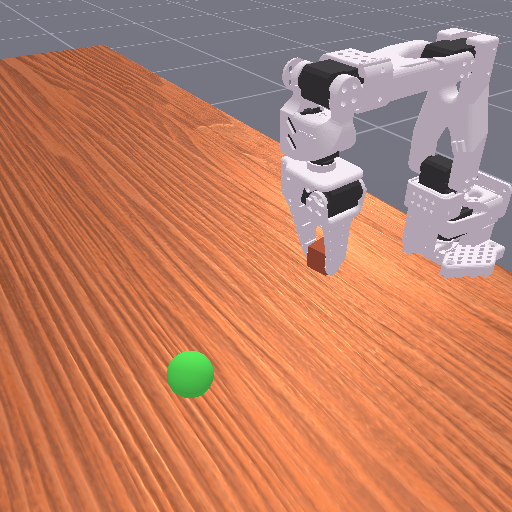}
    \caption{Place}
  \end{subfigure}\hfill
  \begin{subfigure}[t]{0.192\textwidth}
    \includegraphics[width=\linewidth]{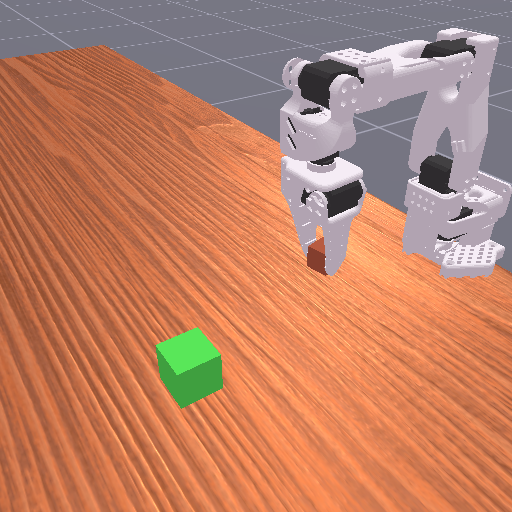}
    \caption{Stack}
  \end{subfigure}\hfill
  \begin{subfigure}[t]{0.192\textwidth}
    \includegraphics[width=\linewidth]{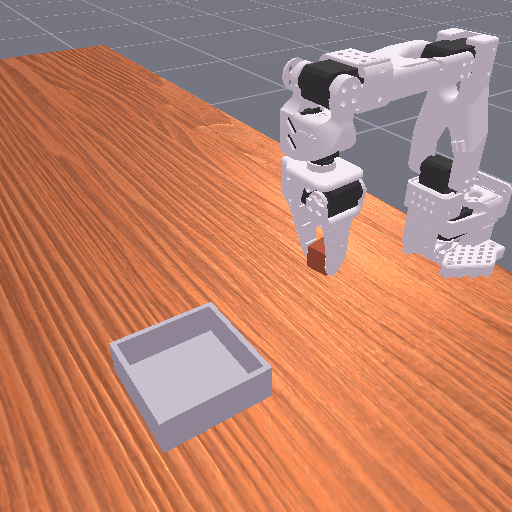}
    \caption{Cup-Align}
  \end{subfigure}\hfill
  \begin{subfigure}[t]{0.192\textwidth}
    \includegraphics[width=\linewidth]{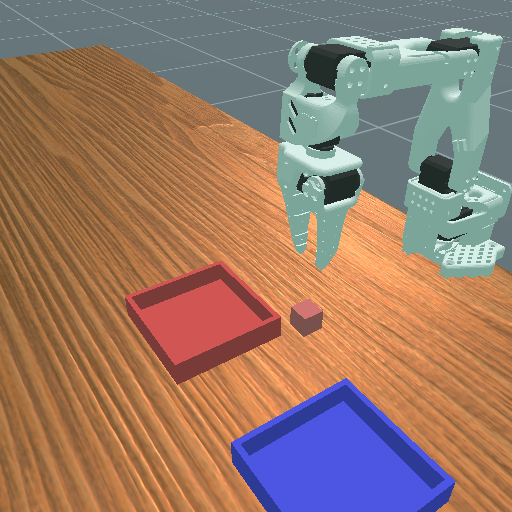}
    \caption{Sort}
  \end{subfigure}
  \caption{The five tasks of the SO-100 manipulation chain, shown at the start of an episode.
    Each task is warm-started from the policy of the task before it, and every task after the first
    begins with the object already held, so the observation and action interfaces are identical
    along the chain. In Sort the object is a cube or a ball with equal probability and its identity
    is withheld from the state vector, so the arm must infer which bin to use from the camera alone.}
  \label{fig:so100-tasks}
\end{figure}

The four tasks with the Franka Panda arm are described in detail below:
\begin{enumerate}
    \item \textbf{Grasp:} the arm must reach the cube resting on the table and close its
      gripper on it, succeeding once the cube is grasped and lifted clear of the surface.
      As with the SO-100, this is the only task that begins with an empty gripper, and it
      is given a shorter horizon than the tasks that follow.

    \item \textbf{Place:} the episode begins with the cube already held at the gripper, and
      a goal position is sampled in the air above the table. The arm must transport the cube
      to the goal and hold it there, so the task rewards carrying and maintaining the grasp
      rather than releasing.

    \item \textbf{Stack:} a second cube is placed on the table within reach and the arm,
      starting from the grasped pose, must stack the carried cube on top of it. Success
      requires the arm to lower the cube onto the base, release it, and leave it at rest, so
      unlike the place task the grasp must eventually be given up at the right moment.

    \item \textbf{Pyramid:} two cubes are pre-placed side by side on the table to form a base
      pair, and the episode begins with a third cube held at the gripper. The arm must stack
      the held cube on the apex formed between the two, which requires finer positioning than
      the single-cube stack because the supporting surface is the seam between two objects.
\end{enumerate}

\begin{figure}[t]
  \centering
  \begin{subfigure}[t]{0.242\textwidth}
    \includegraphics[width=\linewidth]{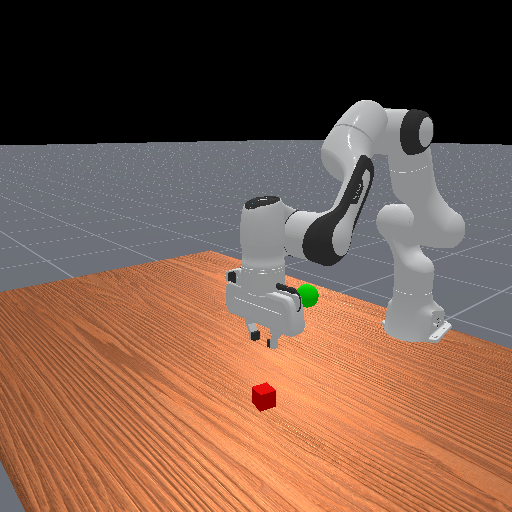}
    \caption{Grasp}
  \end{subfigure}\hfill
  \begin{subfigure}[t]{0.242\textwidth}
    \includegraphics[width=\linewidth]{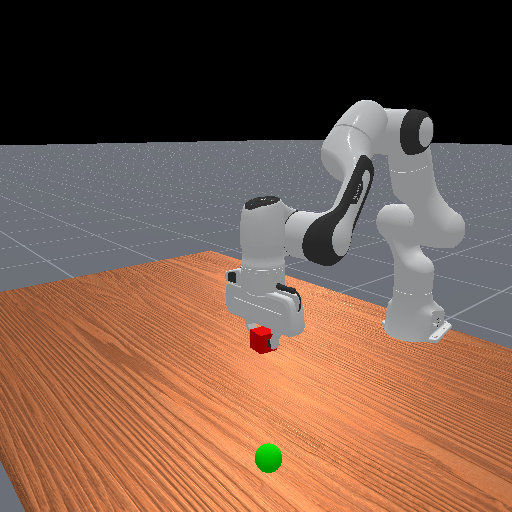}
    \caption{Place}
  \end{subfigure}\hfill
  \begin{subfigure}[t]{0.242\textwidth}
    \includegraphics[width=\linewidth]{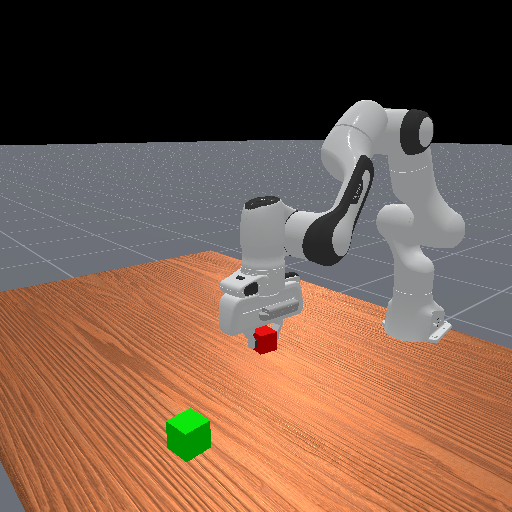}
    \caption{Stack}
  \end{subfigure}\hfill
  \begin{subfigure}[t]{0.242\textwidth}
    \includegraphics[width=\linewidth]{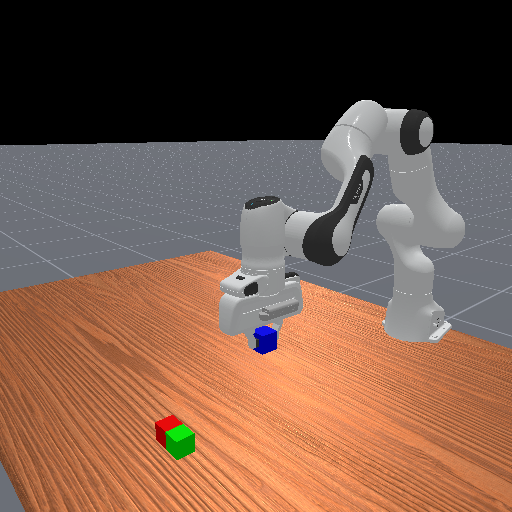}
    \caption{Pyramid}
  \end{subfigure}
  \caption{The four tasks of the Franka Panda manipulation chain, shown at the start of an episode.
    As in the SO-100 chain each task is warm-started from the policy of the task before it, and every
    task after the first begins with the object already held. In Stack the base cube is enlarged
    relative to the carried cube to give a more forgiving landing surface; in Pyramid two cubes are
    pre-placed side by side and the held cube must be set down on the seam between them.}
  \label{fig:panda-tasks}
\end{figure}

\begin{table}[h]
  \centering
  \setlength{\tabcolsep}{4pt}
  \begin{subtable}[t]{\textwidth}
    \centering
    \begin{tabular}{lcccc}
      \toprule
      SO-100 & Skewon & AdamW & Parseval & Muon \\
      \midrule
      Parallel environments / rollout / batch & \multicolumn{4}{c}{$128$ / $50$ / $6400$} \\
      Minibatch size ($32$ minibatches)       & \multicolumn{4}{c}{$200$} \\
      Update epochs                           & \multicolumn{4}{c}{$4$} \\
      Frames per task                         & \multicolumn{4}{c}{$10 \cdot 10^{6}$} \\
      Base learning rate                      & \multicolumn{4}{c}{$3 \cdot 10^{-4}$} \\
      Discount $\gamma$ / GAE $\lambda$ / clip& \multicolumn{4}{c}{$0.95$ / $0.9$ / $0.2$} \\
      Entropy coefficient                     & \multicolumn{4}{c}{$0.01$} \\
      Gradient clipping                       & \multicolumn{4}{c}{$0.5$} \\
      \midrule
      Constrained-matrix learning rate & $10^{-3}$        & ---       & ---       & --- \\
      Encoder manifold learning rate   & $5\cdot10^{-4}$  & ---       & ---       & --- \\
      Muon learning rate               & ---              & ---       & ---       & $5 \cdot 10^{-3}$ \\
      Weight decay                     & ---              & $10^{-4}$ & ---       & $10^{-4}$ \\
      Parseval penalty coefficient     & ---              & ---       & $10^{-3}$ & --- \\
      Penalty target scale             & ---              & ---       & $2.0$     & --- \\
      Penalty reference width          & ---              & ---       & $64$      & --- \\
      \bottomrule
    \end{tabular}
  \end{subtable}

  \vspace{0.8em}

  \begin{subtable}[t]{\textwidth}
    \centering
    \begin{tabular}{lcccc}
      \toprule
      Panda & Skewon & AdamW & Parseval & Muon \\
      \midrule
      Parallel environments / rollout / batch & \multicolumn{4}{c}{$256$ / $64$ / $16384$} \\
      Minibatch size ($32$ minibatches)       & \multicolumn{4}{c}{$512$} \\
      Update epochs                           & \multicolumn{4}{c}{$4$} \\
      Frames per task                         & \multicolumn{4}{c}{$10 \cdot 10^{6}$} \\
      Base learning rate                      & \multicolumn{4}{c}{$3 \cdot 10^{-4}$} \\
      Discount $\gamma$ / GAE $\lambda$ / clip& \multicolumn{4}{c}{$0.8$ / $0.9$ / $0.2$} \\
      Entropy coefficient                     & \multicolumn{4}{c}{$0.01$\,$^{\dagger}$} \\
      Gradient clipping                       & \multicolumn{4}{c}{$0.5$} \\
      \midrule
      Constrained-matrix learning rate & $10^{-3}$        & ---       & ---       & --- \\
      Encoder manifold learning rate   & $5\cdot10^{-4}$  & ---       & ---       & --- \\
      Muon learning rate               & ---              & ---       & ---       & $5 \cdot 10^{-3}$ \\
      Weight decay                     & $0$              & $10^{-4}$ & $0$       & $10^{-4}$ \\
      Parseval penalty coefficient     & ---              & ---       & $10^{-3}$ & --- \\
      Penalty target scale             & ---              & ---       & $2.0$     & --- \\
      Penalty reference width          & ---              & ---       & $64$      & --- \\
      \bottomrule
    \end{tabular}
  \end{subtable}
  \caption{Hyper-parameters for the ManiSkill manipulation chains. Learning rates are constant, with
    no annealing. Muon is applied to the same hidden matrices the other methods constrain or
    penalise, with the output heads, biases, LayerNorm gains and $\log\sigma$ on AdamW.
    $^{\dagger}$The entropy coefficient is $0.003$ rather than $0.01$ on the Panda pyramid task, for
    all methods; this change was the only effective change in making it approach a satisfactory
    success rate.}
  \label{tab:maniskill_hparams}
\end{table}

\begin{table}[t]
  \centering
  \footnotesize
  \setlength{\tabcolsep}{4pt}
  \begin{subtable}[t]{0.49\textwidth}
    \centering
    \begin{tabular}{lcc}
      \toprule
      Task & AdamW & Skewon \\
      \midrule
      Grasp     & \textbf{.88} & .75 \\
      Place     & .88 & \textbf{.94} \\
      Stack     & .56 & \textbf{.69} \\
      Cup-Align & .81 & .81 \\
      Sort      & .88 & \textbf{1.00} \\
      \bottomrule
    \end{tabular}
    \caption{SO-100, five tasks.}
    \label{tab:so100-scratch}
  \end{subtable}
  \hfill
  \begin{subtable}[t]{0.49\textwidth}
    \centering
    \begin{tabular}{lcc}
      \toprule
      Task & AdamW & Skewon \\
      \midrule
      Grasp   & 1.00 & 1.00 \\
      Place   & 1.00 & 1.00 \\
      Stack   & \textbf{.81} & .69 \\
      Pyramid & .00 & .00 \\
      \bottomrule
    \end{tabular}
    \caption{Franka Panda, four tasks.}
    \label{tab:panda-scratch}
  \end{subtable}
  \caption{From-scratch controls for the two manipulation chains. Each task is trained
    independently from random initialisation with no warm start for a single seed. Bold indicates the higher observed
    success rate within each comparison. The corresponding chain results are in
    Table~\ref{tab:manipulation-chains}.}
  \label{tab:manipulation-scratch}
\end{table}

\section{Gram Skewon Derivation}
\label{sec:gram-skewon-derivation}

\begin{algorithm}[t]
\caption{Gram-Skewon (one weight matrix; $\mathrm{NS}_k$ = $k$ Newton--Schulz / Polar-Express steps)}
\label{alg:gskewon}
\begin{algorithmic}[1]
\Require initial weight $W_0 \in \matR^{m \times n}$ of full column rank; iterations $T$; step size
  $\eta > 0$; momentum $\beta$; conditioning cap $\kappa_{\max}$; sign iterations $k$
\Ensure iterates $W_t$ with $W_t^\top W_t = G_0$ for every $t$
\State $U \operatorname{diag}(s) Q^\top \gets \mathrm{svd}(W_0)$ \Comment{once; $O(mn^2)$}
\State $s \gets \max\bigl(s,\, s_{\max}/\kappa_{\max}\bigr)$ \Comment{spectrum floor, Eq.~\eqref{eq:floor}}
\State $V_0 \gets U Q^\top$, \quad $P \gets Q \operatorname{diag}(s) Q^\top$, \quad
       $G_0 \gets P^2$, \quad $M_{-1} \gets 0$
\For{$t = 0, 1, \dots, T-1$}
  \State $\matG_t \gets \nabla_W \mathcal{L}(V_t P)$ \Comment{Euclidean gradient, tall form}
  \State $M_t \gets \beta M_{t-1} + \matG_t$, \quad
         $\widetilde{\matG}_t \gets \matG_t + \beta M_t$ \Comment{ambient Nesterov momentum}
  \State $N_t \gets \skewop\bigl( \widetilde{\matG}_t P V_t^\top \bigr)$
         \label{line:N} \Comment{$= \skewop(\widetilde{\matG}_t W_t^\top)$; $O(m^2 n)$}
  \State $Y_t \gets -\,\skewop\bigl( \mathrm{NS}_k(N_t) \bigr)$
         \Comment{$\approx -\msign(N_t)$, the LMO solution; $O(k m^3)$}
  \State $B_t \gets Y_t V_t$ \label{line:B} \Comment{update direction, $\|B_t\|_{\rot} \le 1$; $O(m^2 n)$}
  \State $V_{t+1} \gets \mathrm{qr}\bigl( V_t + \eta\, B_t \bigr)$
         \Comment{retraction onto $\St(m,n)$; $O(mn^2)$}
  \State $W_{t+1} \gets V_{t+1} P$ \Comment{$W_{t+1}^\top W_{t+1} = P V_{t+1}^\top V_{t+1} P = G_0$}
\EndFor
\end{algorithmic}
\end{algorithm}

Here we derive the algorithm presented above step by step.

\paragraph{The tangent space is unchanged.}
Differentiating the constraint in~\eqref{eq:gram-manifold} gives $A^\top W + W^\top A = 0$ --- the same
equation as for Stiefel, with no dependence on $G_0$.  This yields the fact the method rests on.

\begin{lemma}\label{lem:tangent}
For any $W$ of full column rank,
$T_W \mathcal{M}_{G_0} = \{\, Y W \;:\; Y \in \Skew(m) \,\}$.
\end{lemma}

\begin{proof}
Throughout, let $\Psi : \Skew(m) \to \matR^{m \times n}$, $\Psi(Y) = YW$, which is linear, and let
$h : \matR^{m \times n} \to \operatorname{Sym}(n)$, $h(W) = W^\top W - G_0$, so that
$\mathcal{M}_{G_0} = h^{-1}(0)$.  Note first that every $W \in \mathcal{M}_{G_0}$ automatically has
full column rank: $W^\top W = G_0 \succ 0$ is invertible, so $Wz = 0$ forces $G_0 z = 0$ and hence
$z = 0$.  We prove the two sets are equal by showing (i) the inclusion $\Psi(\Skew(m)) \subseteq
T_W \mathcal{M}_{G_0}$, and (ii) that both are linear subspaces of $\matR^{m \times n}$ of the same
finite dimension.  Since a subspace of a finite-dimensional space that is not the whole space has
strictly smaller dimension, (i) and (ii) together give equality; neither alone would suffice.

\emph{Step 1: $\mathcal{M}_{G_0}$ is an embedded submanifold and $T_W \mathcal{M}_{G_0} = \ker Dh(W)$.}
The differential of $h$ at $W$ is $Dh(W)[A] = A^\top W + W^\top A$, which indeed lands in
$\operatorname{Sym}(n)$ because $(A^\top W + W^\top A)^\top = W^\top A + A^\top W$.  It is surjective
onto $\operatorname{Sym}(n)$: given any $S \in \operatorname{Sym}(n)$, put
$A = \tfrac{1}{2} W G_0^{-1} S$, which is well defined since $G_0$ is invertible.  Using
$S^\top = S$ and $G_0^{-\top} = G_0^{-1}$,
\[
  A^\top W \;=\; \tfrac{1}{2} S^\top G_0^{-\top} W^\top W \;=\; \tfrac{1}{2} S G_0^{-1} G_0 \;=\; \tfrac{1}{2} S,
  \qquad
  W^\top A \;=\; \tfrac{1}{2} W^\top W G_0^{-1} S \;=\; \tfrac{1}{2} G_0 G_0^{-1} S \;=\; \tfrac{1}{2} S,
\]
so $Dh(W)[A] = S$.  Hence $0$ is a regular value of $h$, $\mathcal{M}_{G_0}$ is an embedded
submanifold, its tangent space at $W$ is the kernel of the differential, and
\begin{equation}
  \dim T_W \mathcal{M}_{G_0}
  \;=\; \dim \matR^{m \times n} - \dim \operatorname{Sym}(n)
  \;=\; mn - \frac{n(n+1)}{2}.
  \label{eq:dim-tangent}
\end{equation}

\emph{Step 2: the inclusion.}  Let $Y \in \Skew(m)$.  Then
\[
  Dh(W)[YW] \;=\; (YW)^\top W + W^\top (YW)
  \;=\; W^\top Y^\top W + W^\top Y W
  \;=\; W^\top (Y^\top + Y) W \;=\; 0 ,
\]
since $Y^\top = -Y$.  So $\Psi(Y) \in \ker Dh(W) = T_W \mathcal{M}_{G_0}$.

\emph{Step 3: the kernel of $\Psi$.}  Write $R = \operatorname{range}(W)$, which has $\dim R = n$ by
full column rank, and let $E \in \St(m,n)$ and $E_\perp \in \St(m, m-n)$ be orthonormal bases of $R$
and $R^\perp$, so $[\,E \mid E_\perp\,]$ is orthogonal.  Suppose $YW = 0$ with $Y$ skew.  The columns
of $W$ span $R$, so $Yv = 0$ for all $v \in R$; and then for arbitrary $u \in \matR^m$ and $v \in R$,
\[
  \langle Yu,\, v \rangle \;=\; -\langle u,\, Yv \rangle \;=\; 0 ,
\]
so $\operatorname{range}(Y) \subseteq R^\perp$ as well.  In the block form induced by
$[\,E \mid E_\perp\,]$, these two statements say exactly that the first block column of $Y$ vanishes,
$E^\top Y E = 0$ and $E_\perp^\top Y E = 0$; skewness then forces the first block row to vanish too,
$E^\top Y E_\perp = -(E_\perp^\top Y E)^\top = 0$.  Hence
\[
  Y \;=\; [\,E \mid E_\perp\,]
  \begin{pmatrix} 0 & 0 \\ 0 & Z \end{pmatrix}
  [\,E \mid E_\perp\,]^\top ,
  \qquad Z \in \Skew(m-n),
\]
and conversely every such $Y$ is skew and satisfies $YW = 0$.  Therefore
$\ker \Psi \cong \Skew(m-n)$ and $\dim \ker \Psi = \tfrac{(m-n)(m-n-1)}{2}$.

\emph{Step 4: dimensions agree.}  By rank--nullity applied to $\Psi$,
\begin{align*}
  \dim \Psi(\Skew(m))
  \;=\; & \frac{m(m-1)}{2} - \frac{(m-n)(m-n-1)}{2} \\
  \;=\; & \frac{\bigl(m^2 - m\bigr) - \bigl(m^2 - 2mn + n^2 - m + n\bigr)}{2} \\
  \;=\; & \frac{2mn - n^2 - n}{2}
  \;=\; mn - \frac{n(n+1)}{2},
\end{align*}
which equals $\dim T_W \mathcal{M}_{G_0}$ by~\eqref{eq:dim-tangent}.  With Step 2 this proves the
lemma.
\end{proof}

Lemma~\ref{lem:tangent} states the parametrisation of the tangent space by a skew matrix, the
object Skewon's closed form is built on, survives verbatim at a non-orthonormal $W$.  What does not
survive is the \emph{metric}: the map $Y \mapsto YW$ is an isometry for the spectral norm only when
$W^\top W = I$.  This is the one place where the pretrained case genuinely differs, and we address it
in the choice of metric below rather than by abandoning the closed form.

\paragraph{The rotation metric.}
An update rule also needs to define a norm to say how large a step is.  We use
the norm inherited from the group that acts on the manifold.  Observe that
$\mathcal{M}_{G_0}$ is exactly an orbit of the orthogonal group acting on the left: if $W$ and $W_0$
share a Gram then, by~\eqref{eq:polar} below, they share the factor $P$ and differ only in their
orthonormal factor, so
\begin{equation}
  \mathcal{M}_{G_0} \;=\; \bigl\{\, Q W_0 \;:\; Q \in O(m) \,\bigr\}.
  \label{eq:orbit}
\end{equation}
Preserving the Gramian \emph{is} rotating the columns rigidly in $\matR^m$, and by
Lemma~\ref{lem:tangent} the skew matrices $Y$ are precisely the generators of that action: for any
$Y \in \Skew(m)$ the curve $t \mapsto \exp(tY)W$ satisfies
$\bigl(\exp(tY)W\bigr)^\top \exp(tY) W = W^\top W = G_0$ for every $t$, so it never leaves
$\mathcal{M}_{G_0}$.  We therefore measure a tangent vector by the size of its generator rather than
by its own size, defining the \emph{rotation norm}
\begin{equation}
  \|A\|_{\rot} \;=\; \min \bigl\{\, \|Y\|_2 \;:\; A = YW, \; Y \in \Skew(m) \,\bigr\},
  \qquad A \in T_W \mathcal{M}_{G_0}.
  \label{eq:rot-norm}
\end{equation}
The name is literal: the eigenvalues of a skew $Y$ are $\pm i\theta_k$ with $\theta_k \le \|Y\|_2$, so
a unit-norm generator rotates each invariant $2$-plane by at most one radian, and
$\|A\|_{\rot} \le \eta$ means the step travels at most $\eta$ radians in $O(m)$.  When
$W^\top W = I$ the map $Y \mapsto YW$ is an isometry and $\|\cdot\|_{\rot}$ coincides with the
spectral norm $\|A\|_2$; this equality is what Skewon's closed form relies on, and it is exactly what
fails at a pretrained $W$, where the two norms differ by up to $\kappa(W)$.

\paragraph{The update direction.}
Let $\matG = \partial \mathcal{L} / \partial W$ be the Euclidean gradient.  We take the update to be the following minimisation problem over the
tangent space measured in the rotation norm~\eqref{eq:rot-norm}, that is, over
$\{A \in T_W\mathcal{M}_{G_0} : \|A\|_{\rot} \le 1\}$:
\begin{equation}
  Y^\star \;=\; \operatorname*{arg\,min}_{Y \in \Skew(m),\; \|Y\|_2 \le 1} \; \langle \matG,\, YW \rangle
  \;=\; -\,\msign\!\bigl( \skewop(\matG W^\top) \bigr),
  \qquad \Delta W \;=\; \eta\, Y^\star W .
  \label{eq:gskewon-step_app}
\end{equation}
The closed form follows because $\langle \matG, YW \rangle = \langle \matG W^\top, Y \rangle =
\langle \skewop(\matG W^\top), Y \rangle$ for skew $Y$, and $\msign$ of a skew matrix is skew, so the
minimiser is feasible.  Equation~\eqref{eq:gskewon-step_app} is Skewon's step evaluated at a pretrained
$W$; we verified it against a convex solver at $\kappa(W) = 1, 3, 10, 50$ and recover the same optimum
in every case.

Two properties make $\|\cdot\|_{\rot}$ the right budget here.  First, it bounds the
\emph{relative} functional change uniformly over inputs.  For any $x$, with $y = Wx$,
\begin{equation*}
  \Delta W x \;=\; \eta\, Y^\star (W x) \;=\; \eta\, Y^\star y
  \qquad\Longrightarrow\qquad
  \max_{x \ne 0} \frac{\|\Delta W x\|}{\|W x\|} \;=\; \eta ,
  \label{eq:output-rotation}
\end{equation*}
since $\|Y^\star\|_2 = 1$: every input direction moves by at most $\eta$ \emph{as a fraction of its own
output norm}.  A spectral trust region $\|\Delta W\|_2 \le \eta$ bounds only the absolute change, so
the same budget is a far larger relative perturbation along directions with small $\sigma$ --- precisely
the fragile, near-singular directions of a pretrained checkpoint.  Second, the budget is scale-free: one
global $\eta$ means the same relative change in every layer irrespective of $\|W\|$, which across
\texttt{smolvla\_base} varies by more than an order of magnitude ($\sigma_{\max}$ from $0.05$ to
$3.7$).  A Euclidean trust region cannot do either without per-layer tuning.

\paragraph{Retraction without inverses, via a one-time polar split.}
Applying~\eqref{eq:gskewon-step} to $W$ directly would require retracting onto
$\mathcal{M}_{G_0}$, which in general needs $G_0^{1/2}$ or a Cayley transform.  We avoid this by
factoring the constraint once.  Write the polar decomposition
\begin{equation}
  W_0 \;=\; V_0 P, \qquad V_0 = \msign(W_0) \in \St(m,n), \qquad P = V_0^\top W_0 = (W_0^\top W_0)^{1/2},
  \label{eq:polar}
\end{equation}
so that $\mathcal{M}_{G_0} = \{ V P : V \in \St(m,n) \}$ with $G_0 = P^2$.  Since $YW = (YV)P$, the
Gram-Skewon step on $W$ \emph{is} the ordinary Skewon step on the orthonormal factor $V$, carrying the
pulled-back gradient
\begin{equation}
  \matG_V \;=\; \matG P,
  \qquad\text{because}\qquad
  \langle \matG,\, \Delta V \, P \rangle = \langle \matG P,\, \Delta V \rangle,
  \label{eq:pullback}
\end{equation}
and the direction is unchanged, since $\skewop(\matG_V V^\top) = \skewop(\matG P V^\top) = \skewop(\matG W^\top)$
by symmetry of $P$.  All learning happens in $V$; the factor $P$ is computed once and never updated,
never inverted.  The constraint then holds by construction rather than by correction,
\[
  W^\top W \;=\; P V^\top V P \;=\; P^2 \;=\; G_0 \quad\text{exactly.}
\]
Retracting $V$ rather than $W$ is also numerically cheaper: $V + \eta Y V$ is near-orthonormal, so the
Newton--Schulz retraction converges in two iterations at any conditioning, whereas retracting
$W + \eta Y W$ needs $7$ to $17$ iterations as $\kappa$ grows from $3$ to $200$.

\paragraph{Conditioning: the manifold freezes the spectrum, so it must be chosen once.}
Because $P$ is fixed, the singular values of $W$ are fixed for the entire run --- including any
near-null directions the pretrained checkpoint happens to contain.  Freezing those would both preserve
a degenerate subspace forever and make every $\msign$ slow and inaccurate in low precision.  We
therefore apply a one-time spectrum floor when forming $P$: from the SVD
$W_0 = U \operatorname{diag}(s) Q^\top$, set
\begin{equation}
  s_t = \max\!\bigl(s,\; s_{\max} / \kappa_{\max}\bigr),
  \qquad V_0 = U Q^\top,
  \qquad P = Q \operatorname{diag}(s_t) Q^\top,
  \qquad W \leftarrow V_0 P .
  \label{eq:floor}
\end{equation}
The resulting edit is small, since $V_0$ is an isometry and hence
$\|W_{\text{new}} - W_0\|_F / \|W_0\|_F = \|s_t - s\| / \|s\|$, which is supported only on directions
carrying almost no energy.  For \texttt{smolvla\_base}, $96$ of the $117$ trainable matrices already
satisfy $\kappa \le 33$; the exceptions are the cross-attention key/value projections
($\kappa$ from $287$ to $1.3 \times 10^4$) and \texttt{action\_time\_mlp\_out}
($\kappa \approx 1.9 \times 10^4$), all of which are layers created fresh for the action expert rather
than inherited from the pretrained VLM.  At $\kappa_{\max} = 30$ the floor changes those matrices by
$1$--$2\%$ in Frobenius norm and leaves the rest untouched.  After initialisation,
$\kappa \le \kappa_{\max}$ holds for the whole task chain by construction --- with no regulariser, no
weight decay, and no tuning.

\paragraph{The algorithm.}
Putting these all together, one step on one matrix is one $\msign$ per matrix per step, three matrix products, and no inverse, no Cayley transform, and no eigendecomposition after initialisation.  The momentum buffer $M$ is \emph{ambient}: it accumulates the
Euclidean gradient in $W$-space, before the pull-back and before the sign, and is not parallel-transported
between tangent spaces (we use $\beta = 0.95$ with the Nesterov form, as in Muon).  Since the direction is
recomputed by $\msign$ at every step, the buffer only smooths which tangent direction is selected; it never
moves the iterate off $\mathcal{M}_{G_0}$, because the update is applied to $V$ alone.
When $m \ge 2n$ the $m \times m$ sign can be replaced by a
$\mathrm{QR}$ of $[\,V \mid \matG_V\,]$ followed by a $2n \times 2n$ sign, reducing the cost from
$O(m^3)$ to $O(mn^2)$.  Memory is one fp32 copy of $V$ plus the $n \times n$ factor $P$, roughly $1\times$
the parameter count against AdamW's $2\times$.  Numerically we observe the Gram held to a relative
error of $10^{-6}$ and orthonormality of $V$ to $10^{-8}$ over a full run.

\section{Experimental Details of Real World Experiments}
\label{sec:real_world_details}

\subsection{Real World Task Decriptions}

The task description input to the VLA 
\begin{enumerate}
    \item \textbf{Pick} (\textit{``Pick up the cube''}; 200 demonstrations, $15.6$\,s mean).
    A single cube rests on the table at a position and colour that vary between episodes.
    The arm starts at a fixed rest pose with the gripper closed and must approach the cube,
    open the jaws, close on it, and lift it clear of the surface. This is the only task that
    requires prehension; the remaining four begin with the cube already grasped.

    \item \textbf{Place} (\textit{``Place the cube on the black spot''}; 104 demonstrations,
    $10.1$\,s mean). The episode begins with the cube held in the gripper. The arm must
    transport it to a black disc marked on the table and release it on the target.

    \item \textbf{Stack} (\textit{``Stack the cube on top of the blue cube''}; 200
    demonstrations, $12.6$\,s mean). Starting with a cube in the gripper, the arm must align it
    above a second, blue cube resting on the table and release it so that it remains balanced
    on top. Success requires finer vertical and lateral precision than Place, since the
    supporting face is the width of a single cube.

    \item \textbf{Cup} (\textit{``Place the cube in the blue cup''}; 100 demonstrations,
    $10.6$\,s mean). Starting with a cube in the gripper, the arm must carry it over a blue
    cup and release it inside. The target is a container rather than a surface, so the release
    must clear the rim.

    \item \textbf{Sort} (six instructions, 240 demonstrations, $9.9$\,s mean). Two cups, one
    red and one green, are placed on the table together with a cube that is blue, yellow, or
    orange. The instruction names both the cube and the destination cup, giving six
    combinations of the form \textit{``Put the \{blue, yellow, orange\} cube in the \{red,
    green\} cup''}, with 20 demonstrations each. Unlike the preceding tasks, the scene alone
    does not determine the goal: the same visual observation admits two correct behaviors,
    and only the language instruction disambiguates them.
\end{enumerate}

\subsection{Policy and Backbone}

All real-world runs fine-tune \textbf{SmolVLA}~\citep{shukor2025smolvla} through the LeRobot
framework~\citep{cadene2026lerobot}.  The backbone is the SmolVLM2-500M-Video-Instruct
vision-language model, of which the first $16$ transformer layers are used.  Attached to it is an
\emph{action expert} whose hidden width is $0.75\times$ the VLM width; the expert attends to the
VLM through cross-attention, with a self-attention layer interleaved every second layer.

Observations at each step are two $640\times480$ RGB streams at $30$\,Hz --- one fixed exocentric
camera and one wrist camera --- resized with padding to $512\times512$, the $6$-DoF joint state of
the SO-101 follower arm, and the task string, tokenized to at most $48$ tokens.  A single
observation step is used ($n_{\text{obs}}=1$); no observation history is stacked.  State and action
vectors are zero-padded from $6$ to the model's $32$ dimensions.  Images are passed through
unnormalized; state and action channels are normalized to zero mean and unit variance.

The policy emits an action \emph{chunk} of $50$ future joint commands, trained with the
flow-matching objective of \citet{shukor2025smolvla}: a noise tensor and a time $t$ are sampled, the
noise and the ground-truth chunk are interpolated, and the network regresses the velocity field
connecting them.  At inference the chunk is recovered by integrating that field over $10$ steps, and
all $50$ predicted actions are executed before the next chunk is requested.

\subsection{Which Parameters Are Updated}

We fine-tune in the \emph{expert-only} regime, which is the configuration that isolates the optimizer
comparison from confounds in the pretrained representation.  Concretely:

\begin{itemize}
    \item The vision encoder is frozen and held in evaluation mode.
    \item The entire VLM --- vision \emph{and} language networks --- is frozen and held in evaluation
          mode, so its BatchNorm/dropout statistics do not drift between stages.
    \item Only the action expert, together with the state and action projection layers, receives
          gradients.
\end{itemize}

This leaves $99.9$\,M trainable parameters in $155$ tensors, of which $117$ are matrices,
out of roughly $450$\,M total.  The distinction matters for Gram-Skewon, which acts on matrix-shaped
parameters: the $117$ matrices are exactly the set carried on the Stiefel manifold, while the
remaining $38$ vector-shaped tensors (biases, norms) are updated by AdamW in both arms.  Because the
VLM is frozen throughout the chain, every stage inherits an identical vision-language representation
and the only quantity that accumulates across tasks is the action expert --- so any loss of
plasticity we measure is a property of the expert, not of a drifting backbone.

Normalization statistics are computed once, on the first stage of the chain, and then held fixed for
every subsequent stage.  Recomputing them per stage would silently rescale the action space between
tasks and make retention numbers incomparable.

\subsection{Optimization Hyperparameters}

Both arms share every setting except the optimizer itself:

\begin{center}
\begin{tabular}{ll}
\toprule
Setting & Value \\
\midrule
Batch size            & $32$ \\
Schedule              & constant (no warmup, no decay) \\
Epochs per stage      & $10$ \\
Master weights        & fp32 \\
Seed                  & $1000$ \\
Trainable parameters  & $99.9$\,M (action expert only) \\
\midrule
\multicolumn{2}{l}{\emph{AdamW}} \\
Learning rate         & $1\times10^{-4}$ \\
Weight decay          & $1\times10^{-5}$ \\
$(\beta_1,\beta_2)$   & $(0.9,\,0.95)$ \\
Gradient clip         & $10$ \\
\midrule
\multicolumn{2}{l}{\emph{Gram-Skewon}} \\
Rotation budget       & $1\times10^{-3}$ \\
$\kappa_{\max}$       & $30$ \\
Newton--Schulz steps  & $12$ \\
Momentum              & $0.95$ \\
\bottomrule
\end{tabular}
\end{center}

A constant learning rate is used deliberately.  A decaying schedule would make each stage's final
update smaller than its first, confounding position-in-chain with effective step size, and the
quantity under study is precisely how a stage's position affects what it overwrites.

The Gram-Skewon learning rate is not comparable to AdamW's: it is a rotation budget in radians
applied to the orthonormal factor $V$, not a displacement in parameter space.  The two values were
selected independently, each as the largest that trained stably on the first stage.  We note also
that matrices carried on the manifold cannot receive weight decay --- the constraint already pins
$\|W\|$ --- so the $1\times10^{-5}$ decay is a regularizer present in the AdamW arm alone.

\subsection{Chain Schedule}

Each stage is trained for $10$ epochs over its own dataset and initialized from the final checkpoint
of the preceding stage; no data from earlier stages is replayed.  Step counts follow from the frame
counts at batch size $32$:

\begin{center}
\begin{tabular}{lrrr}
\toprule
Task & Episodes & Frames & Steps \\
\midrule
Pick  & 200 & 77{,}554  & 24{,}250 \\
Place & 104 & 31{,}504  &  9{,}850 \\
Stack & 201 & 66{,}128  & 20{,}650 \\
Cup   & 100 & 31{,}779  &  9{,}950 \\
Sort  & 242 & 62{,}746  & 19{,}650 \\
\midrule
Total & 847 & 269{,}711 & 84{,}350 \\
\bottomrule
\end{tabular}
\end{center}

At every evaluation we additionally record the action MAE of the current policy on a held-out sample
from each \emph{earlier} stage's dataset, which yields the forgetting curve directly from the
training run.

\begin{table}[t]
  \centering
  \footnotesize
  \setlength{\tabcolsep}{3.5pt}
  \begin{subtable}[t]{0.48\textwidth}
    \centering
    \begin{tabular}{lccccc}
      \toprule
      After $\downarrow$ / Eval $\rightarrow$ & Pick & Place & Stack & Cup & Sort \\
      \midrule
      Pick  & $\mathbf{1.14}$ &                 &                 &                 &                 \\
      Place & $2.24$          & $\mathbf{0.82}$ &                 &                 &                 \\
      Stack & $2.97$          & $2.27$          & $\mathbf{0.78}$ &                 &                 \\
      Cup   & $3.61$          & $2.55$          & $2.39$          & $\mathbf{0.98}$ &                 \\
      Sort  & $4.34$          & $3.62$          & $2.89$          & $2.16$          & $\mathbf{0.88}$ \\
      \bottomrule
    \end{tabular}
    \caption{AdamW.}
    \label{tab:mae-adamw}
  \end{subtable}
  \hfill
  \begin{subtable}[t]{0.48\textwidth}
    \centering
    \begin{tabular}{lccccc}
      \toprule
      After $\downarrow$ / Eval $\rightarrow$ & Pick & Place & Stack & Cup & Sort \\
      \midrule
      Pick  & $\mathbf{1.03}$ &                 &                 &                 &                 \\
      Place & $3.01$          & $\mathbf{0.82}$ &                 &                 &                 \\
      Stack & $5.06$          & $2.84$          & $\mathbf{0.98}$ &                 &                 \\
      Cup   & $5.30$          & $3.18$          & $2.44$          & $\mathbf{0.88}$ &                 \\
      Sort  & $7.88$          & $4.67$          & $3.31$          & $2.38$          & $\mathbf{0.91}$ \\
      \bottomrule
    \end{tabular}
    \caption{Gram-Skewon.}
    \label{tab:mae-gramskewon}
  \end{subtable}
  \caption{Action mean absolute error, in degrees, on the five-task real-robot SO-101 chain
    (lower is better). Row gives the stage after which the policy was evaluated, column gives the
    task whose demonstrations it was evaluated on; the diagonal is the policy's own task and the
    off-diagonal entries measure retention of earlier tasks. Sort is the final stage at which both
    optimizers are matched. The two methods are indistinguishable on the diagonal, where every
    entry lies between $0.78$ and $1.14$ with no trend along the chain, so neither loses the
    ability to fit the current task. }
  \label{tab:mae-triangle}
\end{table}

\end{document}